\documentclass[11pt]{article}
\usepackage[a4paper,textwidth=6.0in,textheight=8.5in]{geometry}
\usepackage{amsmath}
\usepackage{amssymb}
\usepackage{amsthm}
\usepackage{natbib}
\bibpunct{(}{)}{;}{a}{,}{,}
\usepackage{graphicx}
\usepackage{url}
\usepackage[x11names]{xcolor}
\usepackage{authblk}
\usepackage{algorithm}
\usepackage{algorithmic}
\usepackage{hyperref}
\hypersetup{colorlinks, linkcolor=blue, citecolor=blue, urlcolor=magenta,
  pdftitle={Continuous-Time Reinforcement Learning for Delayed Dynamical Systems},
  pdfauthor={R\'emy Hosseinkhan-Boucher, Joachim Jobard, Lionel Mathelin, Onofrio Semeraro}}

\newenvironment{keywords}
  {\begin{quote}\small\noindent\textbf{Keywords:}\ \ignorespaces}
  {\end{quote}}
\newcommand{\acks}[1]{\section*{Acknowledgments}#1}

\title{Continuous-Time Reinforcement Learning for Delayed Dynamical Systems}
\usepackage{times}

\author[1]{R{\'e}my Hosseinkhan-Boucher}
\author[2]{Joachim Jobard}
\author[3]{Lionel Mathelin}
\author[3]{Onofrio Semeraro}
\affil[1]{Centre de Math{\'e}matiques Appliqu{\'e}es (CMAP), {\'E}cole polytechnique, Palaiseau, France}
\affil[2]{Inria TAU, Laboratoire Interdisciplinaire des Sciences du Num{\'e}rique, Orsay, France}
\affil[3]{CNRS, Laboratoire Interdisciplinaire des Sciences du Num{\'e}rique, Universit{\'e} Paris-Saclay, Orsay, France}
\affil[ ]{\texttt{remy.hosseinkhan@polytechnique.edu}, \texttt{joachim.jobard@inria.fr},
  \texttt{lionel.mathelin@cnrs.fr}, \texttt{onofrio.semeraro@cnrs.fr}}
\date{}

\usepackage{acro}
\usepackage{amsfonts}
\theoremstyle{plain}
\newtheorem{theorem}{Theorem}
\theoremstyle{definition}
\newtheorem{definition}{Definition}
\newtheorem{remark}{Remark}
\newtheorem{lemma}{Lemma}

\newtheorem{corollary}{Corollary}
\newtheorem{assumption}{Assumption}
\newtheorem{proposition}{Proposition}
\newcommand{\customthmname}{}
\newtheorem*{innercustomthm}{Theorem \customthmname}

\usepackage{mathtools}

\DeclareAcronym{ode}{
  short = ODE,
  long  = Ordinary Differential Equation
}
\DeclareAcronym{rl}{
short = RL,
long = Reinforcement Learning
}
\DeclareAcronym{dde}{
short = DDE,
long = Delay Differential Equation
}
\DeclareAcronym{hjb}{short = HJB, long = Hamilton--Jacobi--Bellman}
\DeclareAcronym{mdp}{short = MDP, long = Markov Decision Process}
\DeclareAcronym{lqr}{short=LQR, long = Linear Quadratic Regulator}

\newcommand{\dd}{\mathrm{d}}

\ifdefined\signatureNotationLayerLoaded\endinput\fi
\let\signatureNotationLayerLoaded\relax

\newcommand{\realNumbers}{\mathbb{R}}

\newcommand{\naturalNumbers}{\mathbb{N}}

\newcommand{\symmetricMatrixSpace}{\mathrm{Sym}}

\newcommand{\compactHistoryWindowSet}{\mathcal{K}}

\newcommand{\controlSpace}{\mathcal{U}}

\newcommand{\admissibleControlSpace}{\mathcal{A}_{\controlSpace}}

\newcommand{\statePoint}{x}

\newcommand{\stateDimension}{d_{\statePoint}}

\newcommand{\controlPoint}{u}

\newcommand{\controlDimension}{d_{\controlPoint}}

\newcommand{\continuousTimePoint}{t}

\newcommand{\timeHorizon}{T}

\newcommand{\tipDirectionVector}{v}

\newcommand{\continuousDynamicsOperator}{f_{0}}

\newcommand{\controlInputMatrix}{g}

\newcommand{\functionalCodomainDimension}{d_{\historyFeatureMap}}

\newcommand{\timeDelayPoint}{\tau}

\newcommand{\initialHistoryFunction}{\varphi}

\newcommand{\linearDelaySystemStateMatrix}{A}

\newcommand{\linearDelaySystemDelayedStateMatrix}{A_1}

\newcommand{\pathVelocity}{\dot{\statePoint}}

\newcommand{\objectiveFunction}{J}

\newcommand{\instantaneousCost}{c}

\newcommand{\statePenaltyMatrix}{Q}

\newcommand{\controlPenaltyMatrix}{R}

\newcommand{\greedyControlLawSign}{-}

\newcommand{\optimisationDirection}{\inf}

\newcommand{\greedyControlLawClosedForm}{\greedyControlLawSign\tfrac{1}{2}\,
  \controlPenaltyMatrix^{-1}\,
  \controlInputMatrix(\historyWindowPath)^{\transpose}\,
  \featureMapTipDerivative(\historyWindowPath)^{\transpose}\,
  \gradientOperator\valueFunctionHead(\historyFeatureMap(\historyWindowPath))}

\newcommand{\discountRate}{\gamma}

\newcommand{\valueFunctional}{V}

\newcommand{\optimalSuperscript}{^{\star}}

\newcommand{\costIntegrationTimeVariable}{s}

\newcommand{\historyWindowPath}{\statePoint_{\continuousTimePoint}}

\newcommand{\historyWindowSpace}{\mathcal{W}}

\newcommand{\euclideanNorm}[1]{\lVert #1 \rVert}

\newcommand{\windowRelativeOffset}{s}

\newcommand{\historyFeatureMap}{\Phi}

\newcommand{\valueFunctionHead}{\Psi}

\newcommand{\headRegularityClass}{C^1}

\newcommand{\featureMapTipDerivative}{D\historyFeatureMap}

\newcommand{\pathSignature}{S}

\newcommand{\slidingWindowSignature}{\pathSignature(\historyWindowPath)}

\newcommand{\signatureTruncationDepth}{N}

\newcommand{\signatureWeightTensor}{\ell}

\newcommand{\timeAugmentedPath}{\tilde{\statePoint}}

\newcommand{\augmentedPathDimension}{2\stateDimension+1}

\newcommand{\tensorProduct}{\otimes}

\newcommand{\tensorAlgebraUnit}{\mathbf{1}}

\newcommand{\pathConcatenation}{\sqcup}

\newcommand{\gradientOperator}{\nabla}

\newcommand{\differentialSymbol}{\mathrm{d}}

\providecommand{\transpose}{\top}

\newcommand{\identityOperator}{\mathrm{Id}}

\newcommand{\krasovskiiTotalDerivative}{L_{\controlPoint}}

\newcommand{\tipExtensionLength}{\delta}

\newcommand{\tipExtensionPath}{\zeta_{\tipExtensionLength}^{\tipDirectionVector}}
\newcommand{\tipExtensionPathFlat}{\zeta_{\tipExtensionLength}^{0}}

\newcommand{\oracleExcessCost}{\mathcal{G}}

\newcommand{\noControlCost}{\objectiveFunction_{0}}
\newcommand{\oracleCost}{\objectiveFunction\optimalSuperscript}

\newcommand{\controlCadence}{\Delta \continuousTimePoint}

\newcommand{\explorationAmplitude}{\sigma}

\newcommand{\explorationCorrelationTime}{\kappa}

\newcommand{\targetState}{\statePoint\optimalSuperscript}

\newcommand{\slidingWindowUpdate}{\triangleright}

\newcommand{\admissibleContinuation}{y}

\renewcommand{\controlSpace}{\realNumbers^{\controlDimension}}            \renewcommand{\admissibleControlSpace}{\mathcal{A}}                       \renewcommand{\slidingWindowSignature}{\pathSignature(\timeAugmentedPath)} 

\newcommand{\supplementRef}[2]{\ref{#1}}
\newcommand{\supplementEqRef}[2]{\eqref{#1}}

\begin{document}

\maketitle

\begin{abstract}
Time delays are common in many fields, such as epidemiology, physiology, and
population dynamics, where they make the system evolution non-Markovian. The
optimal control of this type of dynamics no longer depends on the instantaneous
state alone, but rather on the state's history over a finite interval. This study
develops a well-founded approach to continuous-time reinforcement learning for
non-Markovian control. The central result is a theorem characterising the greedy
control from a learned value function for any history encoding, recovering a
classical Markovian rule as a special case. This applies to both path-signature
and raw-window encodings. Because this characterisation is independent of the
representation, three continuous-time algorithms (value-gradient, actor-critic,
and policy-gradient) approximate this control by different mechanisms. On the
two delay systems, the signature encoding lowers the control cost relative to the
instantaneous state under all three algorithms. The signature representation further benefits from a dimension that is
independent of the history length.
\end{abstract}


\section{Introduction}

\begin{figure}[!t]
  \centering
  \includegraphics[width=0.46\linewidth]{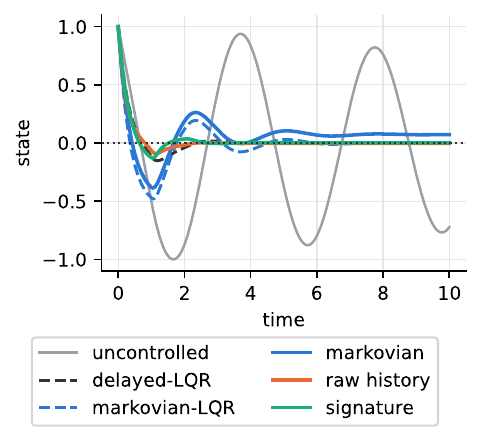}\hfill
  \includegraphics[width=0.33\linewidth,trim=122 20 2 0,clip]{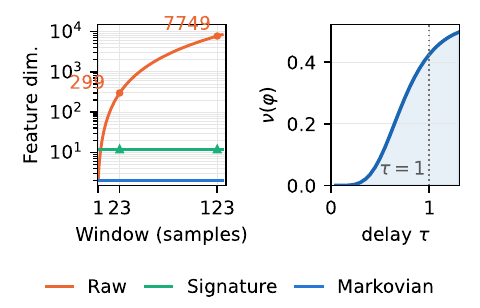}
  \caption{\emph{Left:} A scalar linear delay system ($\pathVelocity(\continuousTimePoint) = \linearDelaySystemDelayedStateMatrix\,\statePoint(\continuousTimePoint - \timeDelayPoint) + \controlInputMatrix\,\controlPoint$, $\linearDelaySystemDelayedStateMatrix = -1.5$, $\timeDelayPoint = 1$), uncontrolled (grey) versus regulated. Three history encodings (Markovian, raw window, signature) learned by the value-gradient algorithm are compared against two dashed references: the exact delayed-LQR oracle (black), which uses the whole history, and the Markovian-LQR oracle (blue), the same synthesis with the delayed term set to zero. Markovian feedback, learned or optimal, overshoots; the history-based controllers track the delayed-LQR oracle. A single held-out seed. The greedy control for any history encoding is the subject of Theorem~\ref{th:verification}. \emph{Right:} intrinsic non-Markovianity~\eqref{eq:nonmarkovianity} of the same system against the delay $\timeDelayPoint$, at the constant initial history $\initialHistoryFunction \equiv 1$. It rises monotonically from $0$ (the instantaneous state suffices), which motivates encoding the history; the delay $\timeDelayPoint = 1$ used in the experiments is marked.}
  \label{fig:intro}
  \end{figure}

Time delays are ubiquitous in the dynamics of natural and engineered systems: the incubation period of an
epidemic, the maturation lag of a population, the transport delay of a chemical reactor or a
communication channel~\citep{dadeboOptimalControlTimedelay1992,smithIntroductionDelayDifferential2011}.
A system with a delay is \emph{non-Markovian}: its evolution is not governed by its instantaneous
state but by the segment of trajectory over an interval of the recent
past~\citep{haleFunctionalDifferentialEquations1971}. Its optimal control is, accordingly, a
functional of that history, and a controller reading only the current state cannot in general be
optimal.
Figure~\ref{fig:intro} (left) makes this concrete on a scalar delay system: the Markovian-LQR oracle overshoots the setpoint, while the delayed-LQR oracle reaches it, and the learned history encodings recover the optimum. The right panel quantifies this: the excess cost of the best static linear feedback over the history-based optimum grows with the delay.

\ac{rl}~\citep{bertsekas1996,sutton1998reinforcement,agarwalReinforcementLearningTheory2021,meynControlSystemsReinforcementLearning2022}
rests on the premise that the future depends only on the present state. It
builds on \ac{mdp} theory~\citep{puterman2014markov}, usually cast in discrete time through the
Bellman equation. In continuous time, that equation becomes the \ac{hjb}
equation~\citep{doyaReinforcementLearningContinuous2000,munosPolicyGradientContinuous}. Here the value is a function of the current state, and the greedy control follows from its gradient.
A delay invalidates this premise: the value becomes a functional of the history window, and both its
representation and the extraction of a control command from it must be reconsidered.

Each part of the problem has a candidate tool. To represent a functional of a path, the signature
transform~\citep{chen1954iterated,bonnierDeepSignatureTransforms2019,fermanianFunctionalLinearRegression2022}
provides a graded family of features that is universal for continuous functionals. This family has
proven effective in practice, both for multivariate time-series feature
extraction~\citep{morrillGeneralisedSignatureMethod2021} and for learning the solution map of a controlled
differential equation from sparsely observed series~\citep{bleisteinLearningDynamicsSparsely2023}. To extract a
control from a learned value functional in continuous time, the greedy map of the \ac{hjb} equation expresses the
control command in terms of the gradient of the value. In the Markovian case this is the value-gradient
method~\citep{doyaReinforcementLearningContinuous2000}, valid only when the value is a function of the
instantaneous state. However, no principled statement gives the greedy
control implied by a \emph{learned} value functional under an arbitrary encoding of the
history. This paper derives that control, in closed form for control-affine dynamics and a quadratic
cost, and evaluates three continuous-time learners that approximate it. The four contributions follow.

\paragraph{Contributions.}
\begin{itemize}
  \item A representation-agnostic characterisation of the value's instantaneous-state derivative: for
    any feature map with a linear instantaneous-state derivative and any output map of class
    $\headRegularityClass$, the derivative of the value along the trajectory factorises into the
    feature-map instantaneous-state derivative and the output-map gradient. This isolates the single
    quantity a value-based learner must compute, independently of the control-affine structure.
  \item A closed-form extraction of the greedy control from that factorisation, under control-affine
    dynamics and a quadratic cost. It is unique, and reproduces the value-gradient law of
    \citet{doyaReinforcementLearningContinuous2000} when the feature map is the instantaneous state.
  \item The recovery of three history encodings (the Markovian evaluation, the discretised window
    and the path signature) as instances of one theorem, differing only in their instantaneous-state
    derivative.
  \item Three continuous-time algorithms that approximate this control by distinct mechanisms: the value
    gradient reads the closed-form extraction directly, the actor-critic makes it the target of a
    separate policy, and the policy gradient reaches the same optimum through realised cost without
    computing it. An empirical study on delay systems then examines whether encoding the history
    lowers the control cost.
\end{itemize}

\section{Related work}
\label{sec:related}

\paragraph{Continuous-time reinforcement learning.}
In continuous time the Bellman recursion is replaced by the \ac{hjb} equation. The greedy control
is read from the value gradient in \citet{doyaReinforcementLearningContinuous2000}, where it is
also compared against a continuous actor-critic and a policy-gradient method; the policy-gradient
side is developed by Munos~\citeyearpar{munosReinforcementLearningContinuous1997,munosStudyReinforcementLearningViscosity2000,munosPolicyGradientContinuous}.
The continuous-time model-based reinforcement learning of
\citet{yildizContinuousTimeModelBasedReinforcement2021}, which infers the dynamics with neural
ordinary differential equations and solves the control task with a continuous-time actor-critic,
motivates the continuous-time setting adopted here. The formulation has since been developed along
several lines: entropy-regularised stochastic control~\citep{wang2020}, value iteration over
continuous actions, states and time~\citep{lutter2021}, efficient exploration in the model-based
setting~\citep{treven2023}, actor-critic and policy-gradient
theory~\citep{jiaPolicyEvaluationTemporalDifference2022,jiaPolicyGradientActorCritic2022},
Q-learning in continuous time~\citep{jia2023}, and a continuous soft
actor-critic~\citep{hanContinuousSoftActorCritic}.
In each of these works the state is taken to be Markovian; that machinery is retained here, but placed on
the history window of a delay system.

\paragraph{Optimal control of delay systems.}
The control of \acp{dde} is long established in applied
mathematics~\citep{kolmanovskiiAppliedTheoryFunctional1992,smithIntroductionDelayDifferential2011}. In
the linear-quadratic case a functional Riccati system yields the optimal control in closed
form~\citep{vinterKwongInfiniteTimeQuadratic1981,delfourLinearQuadraticDelays1986,kolmanovskiiAppliedTheoryFunctional1992}, which is used here as an exact baseline. The
functional \ac{hjb} equation on which the greedy control law rests is
classical~\citep{kolmanovskiiAppliedTheoryFunctional1992}, its minimax-solution theory is surveyed
by \citet{gomoyunovMinimaxSolutionsHereditary2024}; what is new is the control it implies for a learned, represented value functional.

\paragraph{Learning delay and non-Markovian dynamics.}
Beyond the classical theory, the dynamics of delay and non-Markovian systems have been learned
directly: neural delay differential equations model delayed
dynamics~\citep{zhu2021,monselNeuralDDEsLearnable2024}, and Neural Laplace Control learns a controller
for delayed systems in the Laplace domain~\citep{holtNeuralLaplaceControla}. These encode the history
through a learned neural state, not a path signature.

\paragraph{Signatures as feature maps.}
The signature transform~\citep{chen1954iterated} linearises continuous functionals of a
path~\citep{chevyrev2025primersignaturemethodmachine} and is a universal feature map for sequential
data: within deep architectures~\citep{bonnierDeepSignatureTransforms2019,kidgerNeuralControlledDifferential2020}, for multivariate
time-series classification~\citep{morrillGeneralisedSignatureMethod2021}, and for functional
regression~\citep{fermanianFunctionalLinearRegression2022}.

\paragraph{Signatures for non-Markovian dynamics.}
Closest to the present setting, signatures represent path-dependent, non-Markovian objects: value
functionals in optimal execution and derivative pricing~\citep{arribasDerivativesPricingUsing2018}, the
solution map of a controlled differential equation learned from sparse
observations~\citep{bleisteinLearningDynamicsSparsely2023}, a rough-differential-equation approach to
continuous-time non-Markovian stochastic control~\citep{hoglundNeuralRDEApproach2023a}, signatures
for linear-quadratic stochastic control~\citep{aqshaSolvingLinearQuadratic2026} and data-driven
control~\citep{scampicchioRoleSignatureTransform2025}, Bellman equations generalised for trajectory
tracking~\citep{ohnishi2024}, and the history of non-Markovian
dynamical systems encoded for prediction~\citep{pradeleixLearningNonMarkovianDynamical2025}. In each, the
\emph{value} or the dynamics is represented. The theorem established here instead extracts the
\emph{control} from the represented value, and does so in a representation agnostic way: it holds for any
feature map admitting a linear instantaneous-state derivative, the signature being one instance
alongside the Markovian state and the discretised window.

\section{Preliminaries}

\paragraph{Controlled delay systems.}
Fix a delay $\timeDelayPoint \in [0, +\infty)$ and dimensions $\stateDimension, \controlDimension \in \naturalNumbers$, and let $\historyWindowSpace = \mathrm{Lip}([-\timeDelayPoint, 0], \realNumbers^{\stateDimension})$ be the space of Lipschitz history windows. At each time $\continuousTimePoint \in [0, +\infty)$, the history window $\historyWindowPath \in \historyWindowSpace$ is the segment of the state trajectory over the last $\timeDelayPoint$ units of time, $\historyWindowPath : [-\timeDelayPoint, 0] \to \realNumbers^{\stateDimension},\ \windowRelativeOffset \mapsto \statePoint(\continuousTimePoint + \windowRelativeOffset)$. A controlled system is governed by
\begin{equation}
  \label{eq:plant-general}
  \pathVelocity(\continuousTimePoint) = f(\historyWindowPath, \controlPoint(\continuousTimePoint)) ,
\end{equation}
with $f : \historyWindowSpace \times \realNumbers^{\controlDimension} \to \realNumbers^{\stateDimension}$ continuous and Lipschitz on bounded sets, and with control $\controlPoint : [0, +\infty) \to \realNumbers^{\controlDimension}$ piecewise continuous, having finitely many discontinuities on every bounded interval. For $\timeDelayPoint = 0$, the window reduces to the instantaneous state $\statePoint(\continuousTimePoint) \in \realNumbers^{\stateDimension}$ and the system is an ordinary differential equation; for $\timeDelayPoint > 0$ it is a delay (more generally, functional) differential equation whose state is the whole window $\historyWindowPath$, not the point $\statePoint(\continuousTimePoint)$, so that a controller reading only $\statePoint(\continuousTimePoint)$ cannot in general be optimal, by a margin Figure~\ref{fig:intro} (right) measures.
The initial-value problem with continuously differentiable history $\initialHistoryFunction \in \historyWindowSpace$ has a unique solution~\citep{haleFunctionalDifferentialEquations1971,kuangDelayDifferentialEquations1993,smithIntroductionDelayDifferential2011}, and~\eqref{eq:plant-general} then holds for almost every $\continuousTimePoint \in (0, +\infty)$; see Appendix~\supplementRef{app:sec:note-setting}{D}.

\paragraph{Objective and value.}
Let $\symmetricMatrixSpace^{\stateDimension}$ be the space of symmetric $\stateDimension \times \stateDimension$ matrices. For a state penalty $\statePenaltyMatrix \in \symmetricMatrixSpace^{\stateDimension}$, $\statePenaltyMatrix \succeq 0$, and a control penalty $\controlPenaltyMatrix \in \symmetricMatrixSpace^{\controlDimension}$, $\controlPenaltyMatrix \succ 0$, the control is optimised against the discounted quadratic cost
\begin{equation}
  \label{eq:objective}
  \objectiveFunction(\initialHistoryFunction; \controlPoint)
  = \int_{0}^{+\infty} e^{-\discountRate \costIntegrationTimeVariable}\,
    \instantaneousCost\big(\statePoint(\costIntegrationTimeVariable), \controlPoint(\costIntegrationTimeVariable)\big)\,
    \dd \costIntegrationTimeVariable ,
\end{equation}
with instantaneous cost $\instantaneousCost : \realNumbers^{\stateDimension} \times \realNumbers^{\controlDimension} \to \realNumbers$, $\instantaneousCost(\bar{\statePoint}, \bar{\controlPoint}) = \bar{\statePoint}^{\transpose} \statePenaltyMatrix\, \bar{\statePoint} + \bar{\controlPoint}^{\transpose} \controlPenaltyMatrix\, \bar{\controlPoint}$ for $\bar{\statePoint} \in \realNumbers^{\stateDimension}$ and $\bar{\controlPoint} \in \realNumbers^{\controlDimension}$, discount rate $\discountRate \in (0, +\infty)$, and initial history $\statePoint_0 = \initialHistoryFunction$, with $\initialHistoryFunction \in \historyWindowSpace$. The value of a control from a window $\historyWindowPath \in \historyWindowSpace$ is $\valueFunctional(\historyWindowPath) = \objectiveFunction(\historyWindowPath; \controlPoint)$, and the optimal value is $\valueFunctional\optimalSuperscript(\historyWindowPath) = \optimisationDirection_{\controlPoint} \valueFunctional(\historyWindowPath)$. The optimal value $\valueFunctional\optimalSuperscript$ is assumed \emph{coinvariantly smooth} (\citealp{lukoyanovHamiltonJacobiHereditary2000,plaksin2020,gomoyunovMinimaxSolutionsHereditary2024}; the coinvariant derivative of hereditary control theory, Definition~\supplementRef{app:def:horiz-vert}{D.5}). It then has, at each window, a \emph{horizontal derivative} $\partial\valueFunctional\optimalSuperscript$ measuring the rate of change under the mere passage of time, and a \emph{coinvariant gradient} $\gradientOperator\valueFunctional\optimalSuperscript$ measuring the sensitivity to a displacement of the instantaneous state. Along a trajectory these combine into the \emph{total derivative} of $\continuousTimePoint \mapsto \valueFunctional\optimalSuperscript(\historyWindowPath)$ (Proposition~\supplementRef{app:prop:decomp}{D.1}), a control-independent time-shift of the window plus the response to the instantaneous state, made concrete in Lemma~\ref{lem:tip}. Under this regularity, $\valueFunctional\optimalSuperscript$ obeys a functional Hamilton--Jacobi--Bellman equation, stated in the next section. In the linear-quadratic case the optimal control is known in closed form (Theorem~\ref{th:verification}, the value's instantaneous-state gradient solving a functional Riccati system; \citealp[Theorem~7.3]{vinterKwongInfiniteTimeQuadratic1981}), which provides the exact baseline used in the experiments.

\section{A representation-agnostic characterisation}
\label{sec:theory}

\begin{figure}[t]
\centering
\includegraphics[width=0.6\linewidth]{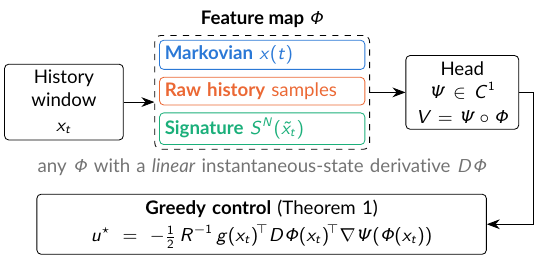}
\caption{One control law, three representations. The value is a feature map $\historyFeatureMap$ on
the history window composed with a differentiable output map $\valueFunctionHead$. For any
$\historyFeatureMap$ admitting a linear instantaneous-state derivative
$\featureMapTipDerivative$, the greedy control follows in closed form from
$\featureMapTipDerivative$ and $\gradientOperator\valueFunctionHead$. The Markovian, discretised-window and path-signature encodings are three
instances.}
\label{fig:schematic}
\end{figure}

The greedy control that a learned value functional implies is derived here for an arbitrary encoding
of the history window, and shown to take a single closed form for every encoding (Figure~\ref{fig:schematic}).

\subsection{The optimal value functional}
For discount rate $\discountRate \in (0, +\infty)$, the optimal value functional
$\valueFunctional\optimalSuperscript(\historyWindowPath)$ satisfies the stationary functional
Hamilton--Jacobi--Bellman equation, posed on the space $\historyWindowSpace$ of history windows as in
hereditary control theory (Appendix~\supplementRef{app:sec:note-setting}{D}),
\begin{equation}
  \label{eq:hjb-theory}
  \discountRate\, \valueFunctional\optimalSuperscript(\historyWindowPath)
  = \optimisationDirection_{\controlPoint \in \controlSpace}
    \big\{
      \instantaneousCost(\statePoint(\continuousTimePoint), \controlPoint)
      + \krasovskiiTotalDerivative
        \valueFunctional\optimalSuperscript(\historyWindowPath)
    \big\},
\end{equation}
with $\krasovskiiTotalDerivative
\valueFunctional\optimalSuperscript(\historyWindowPath)$ the total derivative of
$\valueFunctional\optimalSuperscript$ along the controlled trajectory~\eqref{eq:plant-general}
under the control $\controlPoint$ \citep[page~152]{kolmanovskiiAppliedTheoryFunctional1992}. It
depends on the control only through the instantaneous control signal
$\controlPoint(\continuousTimePoint)$ (Proposition~\supplementRef{app:prop:decomp}{D.1}). The infimum
in~\eqref{eq:hjb-theory} therefore ranges over control values, and
$\krasovskiiTotalDerivative$ is read with $\controlPoint \in \controlSpace$, by the abuse of
notation stated in Appendix~\supplementRef{app:sec:note-setting}{D} just before
Proposition~\supplementRef{app:prop:hjb}{D.2}. This is the infinite-horizon
discounted, deterministic form of the classical finite-horizon verification theorem
\citep[Theorem~6.1.1]{kolmanovskiiAppliedTheoryFunctional1992}.

\subsection{The represented value and its derivative}
A learner accesses the value only through a finite-dimensional representation, and the control
depends on how that representation responds to a move of the instantaneous state.
\begin{definition}[Represented value]
\label{def:represented}
A \emph{feature map} is a continuous $\historyFeatureMap : \historyWindowSpace \to
\realNumbers^{\functionalCodomainDimension}$, for some $\functionalCodomainDimension \in \naturalNumbers$, and an \emph{output map} is a map
$\valueFunctionHead : \realNumbers^{\functionalCodomainDimension} \to \realNumbers$
of class $\headRegularityClass$. The value is represented as
$\valueFunctional = \valueFunctionHead \circ \historyFeatureMap$.
\end{definition}

The single hypothesis on the feature map is that it is coinvariantly differentiable
(Definition~\supplementRef{app:def:horiz-vert}{D.5}): an infinitesimal advance of the window then splits
into a time-advance term and a term linear in the displacement of the instantaneous state.

\begin{definition}[Instantaneous-state derivative]
\label{def:tip}
A feature map $\historyFeatureMap$ admits an \emph{instantaneous-state derivative} at a window
$\historyWindowPath \in \historyWindowSpace$ if there is a linear map
$\featureMapTipDerivative(\historyWindowPath) : \realNumbers^{\stateDimension} \to
\realNumbers^{\functionalCodomainDimension}$ with, for every
$\tipDirectionVector \in \realNumbers^{\stateDimension}$,
\begin{equation}
  \label{eq:tipderiv-theory}
  \lim_{\tipExtensionLength \to 0^{+}}
  \frac{\historyFeatureMap(\historyWindowPath \slidingWindowUpdate \tipExtensionPath)
        - \historyFeatureMap(\historyWindowPath \slidingWindowUpdate \tipExtensionPathFlat)}
       {\tipExtensionLength}
  = \featureMapTipDerivative(\historyWindowPath)\, \tipDirectionVector .
\end{equation}
\end{definition}

Here $\historyWindowPath \slidingWindowUpdate \tipExtensionPath$ slides the window forward by
$\tipExtensionLength$, appending the straight segment of velocity $\tipDirectionVector$ and
dropping the oldest $\tipExtensionLength$; the flat continuation $\tipExtensionPathFlat$ is the
case $\tipDirectionVector = 0$. Subtracting the flat continuation removes the common time-advance, so $\featureMapTipDerivative$ is the derivative with respect to
the instantaneous state at fixed time.

\begin{assumption}[Linear instantaneous-state derivative]
\label{ass:tip}
\def\coinvariantDefinitionRef{\supplementRef{app:def:horiz-vert}{D.5}}\providecommand{\coinvariantDefinitionRef}{\textbf{??}}Let $w \in \historyWindowSpace$ be continuously differentiable on each of finitely many
subintervals. Each component of the feature map $\historyFeatureMap$ is coinvariantly
differentiable (Definition~\coinvariantDefinitionRef) at $w$.
 \end{assumption}

\begin{lemma}[Instantaneous-state isolation]
\label{lem:tip}
Along the trajectory~\eqref{eq:plant-general},
\begin{equation}
  \label{eq:luv-theory}
  \krasovskiiTotalDerivative \valueFunctional(\historyWindowPath)
  = \gradientOperator\valueFunctionHead(\historyFeatureMap(\historyWindowPath))
    ^{\transpose}
    \big[
      \partial\historyFeatureMap(\historyWindowPath)
      + \featureMapTipDerivative(\historyWindowPath)\,
        \pathVelocity(\continuousTimePoint)
    \big],
\end{equation}
where $\partial\historyFeatureMap(\historyWindowPath)$ is the horizontal derivative of
Definition~\supplementRef{app:def:horiz-vert}{D.5}, which does not depend on the control.
\end{lemma}
The chain rule applies since $\valueFunctionHead \in \headRegularityClass$; the instantaneous-state
term follows from Assumption~\ref{ass:tip}, and $\partial\historyFeatureMap$ is control-independent
because the control acts only at the instantaneous state. That term is never computed; only its
independence of the control is used. Proved in Appendix~\supplementRef{app:sec:note-proofs}{H}.

\subsection{The greedy control}
The greedy control is the instantaneous minimiser of the right-hand side of the
Hamilton--Jacobi--Bellman equation. Specialise the system~\eqref{eq:plant-general} of the
Preliminaries to the \emph{control-affine} case, in which the right-hand side is
affine in the control:
\begin{equation}
  \label{eq:plant-theory}
  \pathVelocity(\continuousTimePoint)
  = \continuousDynamicsOperator(\historyWindowPath)
  + \controlInputMatrix(\historyWindowPath)\,\controlPoint(\continuousTimePoint) ,
\end{equation}
with drift $\continuousDynamicsOperator : \historyWindowSpace \to
\realNumbers^{\stateDimension}$ and input operator $\controlInputMatrix : \historyWindowSpace
\to \realNumbers^{\stateDimension \times \controlDimension}$, both of class $C^{1}$. The control
enters the window's evolution only through the instantaneous-state velocity, so by
Lemma~\ref{lem:tip} the instantaneous-state term of the value's total derivative is affine in the
control and the Hamilton--Jacobi--Bellman minimisation~\eqref{eq:hjb-theory} has a unique
closed-form solution.
\begin{theorem}[Representation-agnostic verification]
\label{th:verification}
Consider a control-affine delay system with quadratic control cost
($\controlPenaltyMatrix \succ 0$), and a trajectory of it. Let the value be represented as
$\valueFunctional = \valueFunctionHead \circ \historyFeatureMap$, with output map
$\valueFunctionHead \in \headRegularityClass$ and feature map $\historyFeatureMap$ each of
whose components is coinvariantly differentiable, with linear instantaneous-state derivative
$\featureMapTipDerivative$, and let
$\valueFunctional$ satisfy the functional Hamilton--Jacobi--Bellman equation. At each time
$\continuousTimePoint \in (0, +\infty)$ outside the discontinuities of the control, with
$\historyWindowPath$ the history window and
$\statePoint(\continuousTimePoint) = \historyWindowPath(0)$ the instantaneous state, the
greedy control
\begin{equation}
  \controlPoint\optimalSuperscript(\continuousTimePoint)
  = \arg\optimisationDirection_{\controlPoint \in \controlSpace}
    \Big\{
      \instantaneousCost(\statePoint(\continuousTimePoint), \controlPoint)
      + \krasovskiiTotalDerivative \valueFunctional(\historyWindowPath)
    \Big\}
\end{equation}
is unique and given in closed form by
\begin{equation}
  \label{eq:conclusion}
  \controlPoint\optimalSuperscript(\continuousTimePoint) = \greedyControlLawClosedForm .
\end{equation}
When $\valueFunctional = \valueFunctional\optimalSuperscript$ and the transversality condition
$\lim_{T \to \infty} e^{-\discountRate T}\, \valueFunctional(\statePoint_{T}) = 0$ holds along the
trajectory ($\statePoint_{T}$ the history window at time $T$),
$\controlPoint\optimalSuperscript$ is optimal.
 \end{theorem}

The conclusion factorises through the instantaneous-state derivative
$\featureMapTipDerivative(\historyWindowPath)$ and the output-map gradient
$\gradientOperator\valueFunctionHead$ (one automatic-differentiation evaluation).
No hypothesis on $\historyFeatureMap$ beyond Assumption~\ref{ass:tip} enters,
which is what makes the statement representation-agnostic. The proof, through the functional
Hamilton--Jacobi--Bellman equation (Proposition~\supplementRef{app:prop:hjb}{D.2}) and a verification argument
(Proposition~\supplementRef{app:prop:verification}{D.3}), is given in Appendix~\supplementRef{app:sec:note-proofs}{H}.

\subsection{Instantiations}
Each representation is an instance of Theorem~\ref{th:verification}, obtained by
computing its instantaneous-state derivative; the derivations are given in Appendix~\supplementRef{app:sec:note-instantiations}{G}
(Corollaries~\supplementRef{app:cor:markovian}{G.1}--\supplementRef{app:cor:signature}{G.3}).

\begin{corollary}[Markovian features; Doya 2000]
\label{cor:Markovian}
For evaluation at the instantaneous state, $\historyFeatureMap(\historyWindowPath) =
\historyWindowPath(0) = \statePoint(\continuousTimePoint)$, the instantaneous-state derivative is the
identity,
\begin{equation*}
  \featureMapTipDerivative(\historyWindowPath) = \identityOperator ,
\end{equation*}
and~\eqref{eq:conclusion} reduces to the value-gradient control law of
\citet[Equation~22]{doyaReinforcementLearningContinuous2000}.
\end{corollary}

\begin{corollary}[Discretised history window]
\label{cor:raw}
For $\historyFeatureMap$ sampling the window on a fixed grid of offsets ending at the
instantaneous state, the instantaneous-state derivative injects the velocity into the most recent
sample point alone,
\begin{equation*}
  \featureMapTipDerivative(\historyWindowPath)\, \tipDirectionVector = (0, \ldots, 0, \tipDirectionVector) ,
\end{equation*}
so~\eqref{eq:conclusion} returns the output-map gradient with respect to that sample point, the remaining
sample points being control-independent under~\eqref{eq:luv-theory}.
\end{corollary}

\begin{corollary}[Path signature]
\label{cor:signature}
For $\historyFeatureMap = \pathSignature^{\signatureTruncationDepth}$ of the
augmented window $\timeAugmentedPath = (\statePoint, \continuousTimePoint,
\tfrac{\statePoint(a)}{b-a}\continuousTimePoint) \in \realNumbers^{2\stateDimension + 1}$
(Equation~\supplementEqRef{eq:augmented_path}{A.1}), the instantaneous-state derivative injects the velocity
into the state tensors with zero time-rate and zero basepoint-rate,
\begin{equation*}
  \featureMapTipDerivative(\historyWindowPath)\, \tipDirectionVector =
  \slidingWindowSignature \tensorProduct (\tipDirectionVector, 0, 0) ,
\end{equation*}
obtained from Chen's identity and a first-order expansion of the sliding-window update.
\end{corollary}

\section{Algorithms}
\label{sec:algorithms}
Three continuous-time reinforcement-learning algorithms are considered, each learning the control by
a distinct mechanism: an analytic value gradient, a bootstrapped actor-critic, and a Monte-Carlo
policy gradient.
Pseudocode for the three is given in Appendix~\supplementRef{sec:pseudocode}{B}.

\paragraph{Value gradient.}
The value gradient learns only the critic $\valueFunctional = \valueFunctionHead \circ
\historyFeatureMap$ and reads the control from it in closed form. The output map $\valueFunctionHead$ is
fit so that $\valueFunctional$ satisfies the functional Hamilton--Jacobi--Bellman
equation~\eqref{eq:hjb-theory} along sampled trajectories. The control at each instant is
Equation~\eqref{eq:conclusion}: the output-map gradient $\gradientOperator\valueFunctionHead$ is
evaluated by automatic differentiation and contracted with the instantaneous-state derivative
$\featureMapTipDerivative$. No policy is represented. This is the value-gradient method of
\citet{doyaReinforcementLearningContinuous2000}, instantiated on the functional state.

\paragraph{Actor-critic.}
The actor-critic learns a critic and, separately, a policy that approximates the greedy control. The
critic is fit as above; the policy is updated by a policy-gradient step weighted by the
critic's temporal-difference error~\citep{doyaReinforcementLearningContinuous2000}. The improvement signal is \emph{bootstrapped}:
it uses the critic's own value estimate rather than a realised cost. The actor-critic reaches this
control by iterative improvement through the critic, not by the analytic extraction of the value
gradient; the input operator $\controlInputMatrix$, on which the closed form~\eqref{eq:conclusion}
depends, never enters.

\paragraph{Policy gradient.}
The policy gradient learns a policy directly, with no control read from a critic. The policy is
updated by the Monte-Carlo gradient of the discounted
cost~\citep{sutton1998reinforcement,munosPolicyGradientContinuous}, the update signal being the
realised cost of the trajectory actually followed; no bootstrap enters. Sharing neither the analytic
extraction of the value gradient nor the bootstrapped critic of the actor-critic, it is the most
independent of the three.

\section{Experiments}
\label{sec:experiments}

The empirical study specialises the general objects of the theory: each environment is an instance
of the controlled delayed system, each representation an instance of the feature map
$\historyFeatureMap$, and each learner one of the three algorithms above.

\subsection{Environments}
The three environments span the delay-free linear, the delayed linear and the delayed nonlinear
regimes.
What a delay costs a controller that ignores the history is quantified as follows. For an initial
history $\initialHistoryFunction \in \historyWindowSpace$, let
$\objectiveFunction\optimalSuperscript(\initialHistoryFunction)$ be the optimum
of~\eqref{eq:objective} over admissible controls, and let
$\objectiveFunction\optimalSuperscript_{\mathrm{markov}}(\initialHistoryFunction)$ be the optimum
over the static linear memoryless feedbacks $\controlPoint(\continuousTimePoint) = -K
\statePoint(\continuousTimePoint)$, $K \in \realNumbers^{\controlDimension \times \stateDimension}$.
The \emph{intrinsic non-Markovianity} of a system at $\initialHistoryFunction$ is
\begin{equation}
  \label{eq:nonmarkovianity}
  \nu(\initialHistoryFunction)
  = \frac{\objectiveFunction\optimalSuperscript_{\mathrm{markov}}(\initialHistoryFunction)}
         {\objectiveFunction\optimalSuperscript(\initialHistoryFunction)} - 1 ,
\end{equation}
the relative excess cost of the best static linear feedback. It vanishes when such a feedback
attains the optimum, and grows with the penalty for ignoring the history.
Figure~\ref{fig:intro} (right) reports it for the scalar linear delay system below, against the
delay $\timeDelayPoint$.

\paragraph{Harmonic oscillator (ODE, no delay).}
$\dot\statePoint = \linearDelaySystemStateMatrix\,\statePoint +
\controlInputMatrix\,\controlPoint$, with $\stateDimension = 2$, regulated to the origin. It has no
delay and its drift $\continuousDynamicsOperator$ is linear, so it satisfies the
control-affine and quadratic-cost hypotheses with a Markovian state.

\paragraph{Scalar linear DDE.}
$\dot\statePoint(\continuousTimePoint) = \linearDelaySystemDelayedStateMatrix\,
\statePoint(\continuousTimePoint - \timeDelayPoint) +
\controlInputMatrix\,\controlPoint$, with $\linearDelaySystemDelayedStateMatrix = -1.5$,
$\timeDelayPoint = 1$ and $\stateDimension = 1$, regulated to the origin. It satisfies the same hypotheses
with a genuine single delay, so the value is a functional of the history window and not of
the instantaneous state alone. Figure~\ref{fig:intro} shows this system's regulated trajectories, a
qualitative illustration of the task.

\paragraph{Mackey--Glass limit cycle (nonlinear DDE).}
$\dot\statePoint = -\mu\,\statePoint + p\,
\statePoint(\continuousTimePoint - \timeDelayPoint) \big/
\big(1 + \statePoint(\continuousTimePoint - \timeDelayPoint)^{n}\big) + \controlPoint$,
with $\timeDelayPoint = 6$ and $\stateDimension = 1$. The drift is nonlinear, so the environment
satisfies the control-affine hypothesis (the control enters additively) but not linearity. At
$\timeDelayPoint = 6$, the
uncontrolled system settles on a limit cycle $\statePoint \in [0.83, 1.14]$, regulated to
the setpoint $\targetState = 1$.

The parameter values, the integrator and the time steps are given in
Appendix~\supplementRef{sec:hyperparameters}{C}.

\subsection{Representations}

The represented value is $\valueFunctional = \valueFunctionHead \circ \historyFeatureMap$
(Definition~\ref{def:represented}).

\paragraph{Markovian.} Degree-two monomials of the instantaneous state
$\statePoint(\continuousTimePoint)$; this is the instantiation that recovers the
value-gradient law of \citet{doyaReinforcementLearningContinuous2000}
(Corollary~\ref{cor:Markovian}), whose instantaneous-state derivative is the identity
$\identityOperator$.

\paragraph{Raw history.} Degree-two monomials of the discretised window.

\paragraph{Signature.} The depth $\signatureTruncationDepth=2$ path signature $\pathSignature$
of the time-and-origin-augmented window $\timeAugmentedPath$ (Corollary~\ref{cor:signature}). A
linear form on it approximates any continuous functional of the window
(Theorem~\supplementRef{th:sig-universality}{A.1}, Appendix~\supplementRef{app:sig-def}{A}), which is the rationale for representing the value on the
signature. Its dimension is a
function of the augmented-channel count $\augmentedPathDimension$ and the depth
$\signatureTruncationDepth$ alone, hence invariant to the window length -- unlike raw
history, whose dimension grows with the window: $12$ signature features against $7749$ raw-history
features at the Mackey--Glass window of $123$ samples.

\section{Results}

\begin{figure*}[!t]
  \centering
  \includegraphics[width=0.92\textwidth]{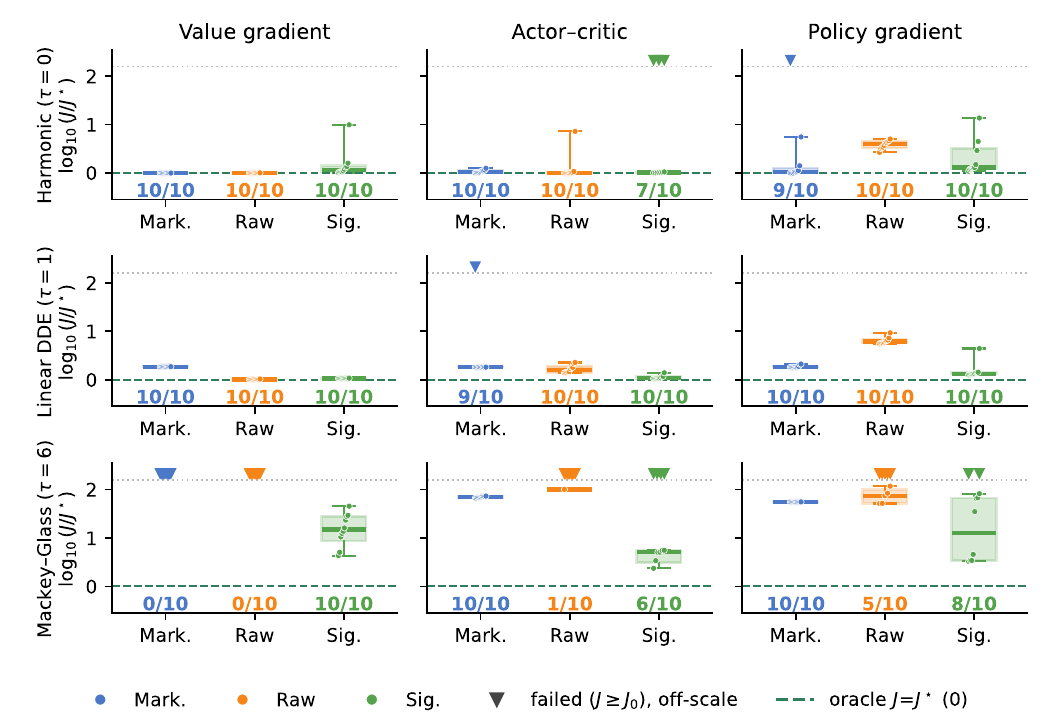}
  \caption{Excess cost over the delayed-LQR oracle,
  $\oracleExcessCost = \log_{10}(\objectiveFunction/\oracleCost)$, across the three environments
  (rows, of increasing delay $0$, $1$, $6$) and the three learners (columns), ten test seeds each.
  Within each panel the three representations are shown side by side; one dot is one seed, the box the
  quartiles, the bar the median. The line $\oracleExcessCost = 0$ is the oracle; lower is better.
  Unreliable seeds (no better than no control, or non-finite) are drawn off-scale above the separator,
  and $k/10$ reports the reliable seeds.}
  \label{fig:results}
\end{figure*}

Figure~\ref{fig:results} reports $\oracleExcessCost$ over the ten test seeds for every environment, learner and representation, with the reliable-seed count $k/10$ and the unreliable seeds drawn off-scale.
The oracle cost $\oracleCost$ is the discounted delayed linear-quadratic-regulator optimum, exact for
the two linear environments; for Mackey--Glass it is the delayed regulator of the system linearised
about $\targetState$, a near-optimal linear reference. A seed is called reliable when the controller
improves on no control, that is, when $\objectiveFunction < \noControlCost$, with $\noControlCost$
the cost of the control $\controlPoint \equiv 0$ from the same initial history. Details on the
evaluation protocol and training are reported in Appendix~\supplementRef{sec:evaluation-training}{I}.

\paragraph{Linear environments.}
On the harmonic oscillator (no delay) every representation regulates near the oracle: median
$\oracleExcessCost$ below $0.11$, except policy-gradient raw history at $0.60$. The scalar linear
delay equation (delay~$1$) already separates them. The Markovian controller pays a fixed penalty,
median $\oracleExcessCost \simeq 0.27$ under all three learners ($\simeq 1.9$ times the oracle cost),
while the signature stays near the oracle ($0.03$ to $0.12$) and raw history is erratic ($0.01$ under
the value gradient to $0.79$ under the policy gradient).

\paragraph{Nonlinear delay environment.}
On the nonlinear Mackey--Glass environment (delay~$6$) the signature is best under every learner, at
median $\oracleExcessCost$ from $0.70$ to $1.17$ (five to fifteen times the oracle cost), and it is the
only representation with reliable seeds under the value gradient ($10/10$). The Markovian
representation fails on every seed under the value gradient ($0/10$); under the other two learners it
improves on no control on every seed, but stays at $\oracleExcessCost$ between $1.74$ and $1.85$, a
cost $4.4$ to $13.8$ times that of the signature. Raw history is worse and the least reliable ($1.87$
to $2.00$, with $1/10$ and $5/10$ reliable seeds). This gap is the central empirical finding.

\section{Conclusion}
Encoding the history and computing the control from a learned value are thus separate problems:
the encoding enters the greedy control only through the instantaneous-state derivative of its
feature map (Theorem~\ref{th:verification}), so that any encoding with a computable derivative
extends the value-gradient method of \citet{doyaReinforcementLearningContinuous2000} to delay
systems. The encoding then decides the outcome: on the two delay systems the signature lowers the
cost relative to the instantaneous state under all three learners, and on Mackey--Glass, where the
raw window is the least reliable encoding, it attains the lowest cost. The remaining gap to the
oracle motivates a further step: since the control depends on the learned value only through the
output-map gradient contracted with this derivative, the critic can be trained on this quantity
directly.

\acks{This work was granted access to the HPC resources of IDRIS under the allocation
AD011017856R1 made by GENCI.}

\clearpage
\appendix
\setcounter{secnumdepth}{2} 

\counterwithin{theorem}{section}
\counterwithin{proposition}{section}
\counterwithin{lemma}{section}
\counterwithin{corollary}{section}
\counterwithin{definition}{section}
\counterwithin{assumption}{section}
\counterwithin{remark}{section}
\counterwithin{property}{section}

\section{Signature background}
\label{app:sig-def}

The signature transform, its universal non-linearity, Chen's identity and the first-order
expansion of the signature are standard. Self-contained analytic treatments are given by
\citet{frizMultidimensionalStochasticProcesses}; the use of the signature as a feature map in
machine learning is surveyed by \citet{chevyrev2025primersignaturemethodmachine}. One consequence is used here.

\paragraph{Universality.} The signature linearises continuous functionals of the augmented path.
\begin{theorem}[Signature universality]
\label{th:sig-universality}
Let $\compactHistoryWindowSet$ be a compact set of finite-$1$-variation paths
$x : [a, b] \to \realNumbers^{\stateDimension}$, and let $\timeAugmentedPath$ be the
time-and-origin augmentation
\begin{equation}
  \label{eq:augmented_path}
  \timeAugmentedPath : [a, b] \to \realNumbers^{2\stateDimension + 1},\quad s \mapsto
    \Big( x(s),\, s,\, \tfrac{x(a)}{b - a}\, s \Big).
\end{equation}
For every continuous functional $F : \compactHistoryWindowSet \to \realNumbers$ and every
$\varepsilon > 0$ there is a linear functional $\signatureWeightTensor$ on the signature such that
$\lvert F(x) - \langle \signatureWeightTensor, \pathSignature(\timeAugmentedPath) \rangle \rvert <
\varepsilon$ for every $x \in \compactHistoryWindowSet$.
\end{theorem}
The time and origin coordinates make the augmentation injective and translation-aware, so the linear
span of the signature coordinates separates points and the statement follows from the
Stone--Weierstrass theorem; see
\citet{levinLearningPredictingSignature2016,arribasDerivativesPricingUsing2018,morrillGeneralisedSignatureMethod2021}.
The history windows are Lipschitz with a common constant, and bounded, hence form a compact set for the uniform norm.
On it the truncated signature is Lipschitz, each of its levels being an iterated integral of paths
of uniformly bounded variation. The approximation therefore applies. The represented value is that
same linear form $\langle \signatureWeightTensor, \pathSignature(\timeAugmentedPath) \rangle$
on the depth-$\signatureTruncationDepth$ truncated signature, with weight tensor
$\signatureWeightTensor$.
\section{Algorithm pseudocode}
\label{sec:pseudocode}
The three learners --- value gradient (Algorithm~\ref{alg:vg}), actor--critic
(Algorithm~\ref{alg:ac}) and policy gradient (Algorithm~\ref{alg:pg}) --- are collected here.
They share the feature map $\historyFeatureMap$, the control time step $\controlCadence$, the discount
$\discountRate$ and the exploration model, and differ only in what is represented and in how the
update signal is formed.
Write $\theta$ for the output-map (critic) parameters, so that $\valueFunctional =
\valueFunctionHead_{\theta} \circ \historyFeatureMap$; $w$ for the policy parameters, with $\mu_{w}$
the policy mean; $\xi$ for the zero-mean Ornstein--Uhlenbeck exploration perturbation of standard
deviation $\explorationAmplitude$; and $\eta_{\theta}, \eta_{w}$ for the critic and policy step sizes. The sampled
residual of the Hamilton--Jacobi--Bellman equation~\eqref{eq:hjb-theory} at a window
$\historyWindowPath$ with successor $\historyWindowPath'$ and instantaneous cost $\instantaneousCost$ is
\begin{equation}
  \label{eq:td-residual}
  \delta
  = \instantaneousCost
    + \frac{\valueFunctional(\historyWindowPath') - \valueFunctional(\historyWindowPath)}
           {\controlCadence}
    - \discountRate\, \valueFunctional(\historyWindowPath),
\end{equation}
the finite-difference form of $\instantaneousCost + \krasovskiiTotalDerivative \valueFunctional -
\discountRate\, \valueFunctional$ along the trajectory. For a Gaussian policy of mean $\mu_{w}$ and
standard deviation $\explorationAmplitude$, the score with respect to $w$ is $\gradientOperator_{w} \log \pi =
(\xi/\explorationAmplitude^{2})^{\transpose}\, \gradientOperator_{w} \mu_{w}$, the realised action minus its mean
being $\xi$.

\begin{algorithm}[htbp]
\caption{Value gradient}
\label{alg:vg}
\begin{algorithmic}[1]
\REQUIRE feature map $\historyFeatureMap$; output map $\valueFunctionHead_{\theta}$; critic step size $\eta_{\theta}$; control time step $\controlCadence$; discount $\discountRate$; exploration std $\explorationAmplitude$
\FOR{each episode}
  \STATE reset the system; load the initial history $\initialHistoryFunction$ into the window $\historyWindowPath$
  \WHILE{$\continuousTimePoint < \timeHorizon$}
    \STATE $\controlPoint \leftarrow \greedyControlLawClosedForm$ \COMMENT{Equation~\eqref{eq:conclusion}; $\gradientOperator\valueFunctionHead_{\theta}$ by automatic differentiation}
    \STATE apply $\controlPoint + \xi$; observe instantaneous cost $\instantaneousCost$ and successor window $\historyWindowPath'$
    \STATE form $\delta$ by Equation~\eqref{eq:td-residual}
    \STATE $\theta \leftarrow \theta - \eta_{\theta}\, \gradientOperator_{\theta} \big(\tfrac{1}{2}\, \delta^{2}\, \controlCadence\big)$ \COMMENT{$\valueFunctional(\historyWindowPath')$ held as a fixed bootstrap target}
    \STATE $\historyWindowPath \leftarrow \historyWindowPath'$
  \ENDWHILE
  \STATE evaluate without exploration; retain the best-scoring $\theta$
\ENDFOR
\end{algorithmic}
\end{algorithm}

\begin{algorithm}[htbp]
\caption{Actor--critic}
\label{alg:ac}
\begin{algorithmic}[1]
\REQUIRE feature map $\historyFeatureMap$; output map $\valueFunctionHead_{\theta}$; policy mean $\mu_{w}$; step sizes $\eta_{\theta}, \eta_{w}$; control time step $\controlCadence$; discount $\discountRate$; exploration std $\explorationAmplitude$
\FOR{each episode}
  \STATE reset the system; load the initial history $\initialHistoryFunction$ into the window $\historyWindowPath$
  \WHILE{$\continuousTimePoint < \timeHorizon$}
    \STATE $\controlPoint \leftarrow \mu_{w}(\historyFeatureMap(\historyWindowPath)) + \xi$; apply it; observe $\instantaneousCost$ and successor window $\historyWindowPath'$
    \STATE form $\delta$ by Equation~\eqref{eq:td-residual}
    \STATE $\theta \leftarrow \theta - \eta_{\theta}\, \gradientOperator_{\theta} \big(\tfrac{1}{2}\, \delta^{2}\, \controlCadence\big)$ \COMMENT{critic: the fit of Algorithm~\ref{alg:vg}}
    \STATE $w \leftarrow w - \eta_{w}\, \delta\, (\xi/\explorationAmplitude^{2})^{\transpose}\, \gradientOperator_{w} \mu_{w}(\historyFeatureMap(\historyWindowPath))$ \COMMENT{score-function step; descends the residual}
    \STATE $\historyWindowPath \leftarrow \historyWindowPath'$
  \ENDWHILE
  \STATE retain the best-scoring $(\theta, w)$
\ENDFOR
\end{algorithmic}
\end{algorithm}

\begin{algorithm}[htbp]
\caption{Policy gradient (Monte-Carlo, no baseline)}
\label{alg:pg}
\begin{algorithmic}[1]
\REQUIRE feature map $\historyFeatureMap$; policy mean $\mu_{w}$; policy step size $\eta_{w}$; control time step $\controlCadence$; discount $\discountRate$; exploration std $\explorationAmplitude$
\FOR{each episode}
  \STATE reset the system; load $\initialHistoryFunction$; roll out $N$ steps to $\timeHorizon$ under $\controlPoint = \mu_{w}(\historyFeatureMap(\historyWindowPath)) + \xi$, recording at each step $k$ the feature $z_{k} = \historyFeatureMap(\historyWindowPath)$, the perturbation $\xi_{k}$ and the instantaneous cost $\instantaneousCost_{k}$
  \STATE cost return-to-go $R_{k} \leftarrow \sum_{j \geq k} e^{-\discountRate (j - k)\controlCadence}\, \instantaneousCost_{j}\, \controlCadence$ for each $k$
  \STATE $w \leftarrow w - \eta_{w}\, \dfrac{1}{N}\sum_{k=1}^{N} R_{k}\, (\xi_{k}/\explorationAmplitude^{2})^{\transpose}\, \gradientOperator_{w} \mu_{w}(z_{k})$ \COMMENT{REINFORCE, advantage $A_{k} = R_{k}$; no critic}
  \STATE retain the best-scoring $w$
\ENDFOR
\end{algorithmic}
\end{algorithm}

\section{Hyperparameters}
\label{sec:hyperparameters}

\paragraph{Fixed across all runs.}
The integrator is a fourth-order Runge--Kutta scheme with integration step
$\controlCadence/4 = 0.0125$, run under the control and temporal-difference time step
$\controlCadence = 0.05$ (uniform across environments). The instantaneous cost is quadratic with
control penalty $\controlPenaltyMatrix = 0.1$ and state penalty $\statePenaltyMatrix$ the
identity. The objective is discounted at rate $\discountRate$, tabulated per environment
below. The value and policy heads are linear forms on the feature
map $\historyFeatureMap$, without a hidden layer, initialised with standard deviation $0.01$.
The truncation depth is $\signatureTruncationDepth = 2$, with time- and origin-augmentation of
the window and no bias channel. Exploration is Ornstein--Uhlenbeck with correlation time
$\explorationCorrelationTime = 1$. Both the actor and the critic use the Adam optimiser under a power-law
rate-decay schedule of exponent $0.6$. Each update consumes a single rollout. Training is
capped at $2000$ episodes, with patience-$10$ early stopping evaluated every $50$ episodes and
best-checkpoint restore; a run is aborted once $\euclideanNorm{\statePoint}$ exceeds $10^{4}$.
The initial history $\initialHistoryFunction$ is fixed per environment. No gradient clipping,
action clamping, or target-network averaging is used. Each learning rate is a continuous-time
rate, multiplied by $\controlCadence$ in the update. What varies per environment is listed in
Table~\ref{tab:per-environment-fixed}.

\paragraph{Environments and representations.}
The harmonic oscillator has $\linearDelaySystemStateMatrix = \left[\begin{smallmatrix} 0 & -1 \\ 1 & 0
\end{smallmatrix}\right]$, $\linearDelaySystemDelayedStateMatrix = 0$ and
$\controlInputMatrix = [0, 1]^{\transpose}$; the scalar linear DDE has
$\linearDelaySystemStateMatrix = 0$ and $\controlInputMatrix = 1$; the Mackey--Glass system has
$\mu = 0.1$, $n = 10$ and $p = 0.2$. Each control step resolves four Runge--Kutta sub-steps, and
the control is held over each control step, which is admissible for the theory. The horizon
$\timeHorizon$ and discount $\discountRate$ are set per environment to the delay scale. All
representations use a window of $\lceil \timeDelayPoint / \controlCadence \rceil + 3$ samples,
and of $10$ samples on the delay-free oscillator (Table~\ref{tab:per-environment-fixed}), a
Markovian window being a single sample. For the harmonic, linear-delay and Mackey--Glass
environments the feature dimensions are $5$, $2$ and $2$ (Markovian), $230$, $299$ and $7749$
(raw history) and $30$, $12$ and $12$ (signature). The learning-rate grid is identical across
representations, so none is favoured by a finer grid.

\begin{table}[tp]
\centering
\caption{Per-environment fixed settings: delay $\timeDelayPoint$, discount rate
$\discountRate$, horizon $\timeHorizon$, exploration amplitude $\explorationAmplitude$, and
history-window length (samples).}
\label{tab:per-environment-fixed}
\setlength{\tabcolsep}{4pt}
\begin{tabular}{lccccc}
\hline
Environment & $\timeDelayPoint$ & $\discountRate$ & $\timeHorizon$ & $\explorationAmplitude$ & Window \\
\hline
Harmonic oscillator & $0$ & $0.5$ & $10$ & $0.5$ & $10$ \\
Scalar linear DDE & $1$ & $0.5$ & $10$ & $0.5$ & $23$ \\
Mackey--Glass limit cycle & $6$ & $0.1$ & $85$ & $0.3$ & $123$ \\
\hline
\end{tabular}
\end{table}

\paragraph{Initial history and no-control reference.}
For Mackey--Glass, $\initialHistoryFunction$ is the developed limit cycle. The uncontrolled
system is evolved for a burn-in of $100$ time units from a fixed off-equilibrium point, so at
$\continuousTimePoint = 0$ the state lies on the attractor. The no-control cost $\noControlCost$ is then the cost
of the sustained cycle over $[0, \timeHorizon]$. For the two linear environments,
$\initialHistoryFunction$ is a fixed off-equilibrium point and $\noControlCost$ is the cost
of the decaying delayed transient. Since $\initialHistoryFunction$ is seed-independent and the uncontrolled rollout is deterministic,
$\noControlCost$ is a single per-environment reference, identical across seeds.

\paragraph{Selection.}
Within a learner the learning-rate grid is identical across representations: the critic rate
ranges over $\{0.03, 0.1, 0.3, 1\}$ for the value gradient, the actor rate over
$\{0.01, 0.1, 1, 10\}$ for the policy gradient, and the actor rate over $\{0.3, 3, 30\}$ crossed
with the critic rate over $\{0.01, 1\}$ for the actor--critic. The exploration amplitude
$\explorationAmplitude \in \{0.3, 0.5\}$ is chosen per environment and shared across the nine
combinations of that environment. Selection is performed on the held-out seeds
$\{40, 41, 42\}$: a (combination, rate) pair is admissible only if it avoids divergence on at
least two of the three seeds, and the admissible pair with the best median relative optimality
is retained. Table~\ref{tab:selected-learning-rates} lists the retained rates; the reported
study uses the disjoint test seeds $\{0, \dots, 9\}$.

\begin{table*}[tp]
\centering
\caption{Selected learning rates per environment, learner, and representation. The
value-gradient entry is the critic rate; the policy-gradient entry the actor rate; the
actor--critic entry the pair (actor rate, critic rate). Rates are the continuous-time rates,
before multiplication by the control time step.}
\label{tab:selected-learning-rates}
\begin{tabular}{llccc}
\hline
Environment & Learner & Markovian & Raw history & Signature \\
\hline
Harmonic oscillator & Value gradient & $1$ & $0.03$ & $1$ \\
 & Policy gradient & $10$ & $0.1$ & $1$ \\
 & Actor--critic & $(3,\,1)$ & $(0.3,\,0.01)$ & $(3,\,1)$ \\
\hline
Scalar linear DDE & Value gradient & $0.1$ & $0.3$ & $1$ \\
 & Policy gradient & $10$ & $0.1$ & $1$ \\
 & Actor--critic & $(30,\,1)$ & $(0.3,\,0.01)$ & $(3,\,0.01)$ \\
\hline
Mackey--Glass limit cycle & Value gradient & $0.1$ & $0.03$ & $0.03$ \\
 & Policy gradient & $0.1$ & $0.01$ & $1$ \\
 & Actor--critic & $(0.3,\,0.01)$ & $(0.3,\,1)$ & $(3,\,0.01)$ \\
\hline
\end{tabular}
\end{table*}

\paragraph{Computing infrastructure.}
All experiments ran on CPU; no GPU was used. Each run occupied a single physical core
(one task, one CPU per task, simultaneous multithreading disabled) of an x86\_64 Linux
node (kernel 5.14, glibc 2.34), in double precision throughout. The memory footprint is
small: the function heads are linear maps over windows of at most $123$ samples. The
software stack is Python 3.12 with JAX and jaxlib 0.10.1 (CPU backend, 64-bit enabled),
Flax 0.12.7, Optax 0.2.8, \texttt{signax} 0.2.1 for the signature transform, NumPy 2.4.6
and SciPy 1.17.1, with Hydra and OmegaConf for configuration management.

\newif\ifstandalone
\standalonefalse
\begingroup
\makeatletter
\let\vtoldlabel\label \let\vtoldref\ref
\renewcommand{\label}[1]{\vtoldlabel{app:#1}}\renewcommand{\ref}[1]{\vtoldref{app:#1}}\@ifundefined{ltx@label}{}{\let\vtoldltxlabel\ltx@label \def\ltx@label#1{\vtoldltxlabel{app:#1}}}\makeatother
\section{Setting and standing hypotheses}\label{sec:note-setting}

Throughout, $\timeDelayPoint \in (0, +\infty)$ is the length of the history window,
$\continuousTimePoint \in [0, +\infty)$ the time, $\stateDimension \in \naturalNumbers$ the state dimension and
$\controlDimension \in \naturalNumbers$ the control dimension. The state at time
$\continuousTimePoint$ is $\statePoint(\continuousTimePoint) \in
\realNumbers^{\stateDimension}$ and the control is $\controlPoint(\continuousTimePoint)
\in \realNumbers^{\controlDimension}$.

The delay system is a controlled retarded functional differential equation, in the
classical sense of \citet{haleFunctionalDifferentialEquations1971}, \citet{kolmanovskiiAppliedTheoryFunctional1992}, \citet{kuangDelayDifferentialEquations1993}, and
\citet{smithIntroductionDelayDifferential2011}. Its state is the segment of trajectory over the last $\timeDelayPoint$
units of time, not the instantaneous value $\statePoint(\continuousTimePoint)$. The
controlled variant is introduced here.

\begin{definition}[Controlled retarded functional differential equation]
\label{def:dde}
Let $\historyWindowSpace = \mathrm{Lip}([-\timeDelayPoint, 0], \realNumbers^{\stateDimension})$,
with the uniform norm. Let
$f : \historyWindowSpace \times \controlSpace \to \realNumbers^{\stateDimension}$ be continuous and
Lipschitz on bounded sets. Let $\statePoint : [-\timeDelayPoint, +\infty) \to \realNumbers^{\stateDimension}$ be
locally Lipschitz. Let $\controlPoint : [0, +\infty) \to \controlSpace$ be piecewise continuous, with finitely many
discontinuities on every bounded interval. For
$\continuousTimePoint \in [0, +\infty)$, let $\historyWindowPath \in \historyWindowSpace$ be given
by
\begin{equation}
  \historyWindowPath(\windowRelativeOffset)
  = \statePoint(\continuousTimePoint + \windowRelativeOffset),
  \qquad \windowRelativeOffset \in [-\timeDelayPoint, 0] .
\end{equation}
Its \emph{instantaneous state} is $\historyWindowPath(0) = \statePoint(\continuousTimePoint)$, and
$\initialHistoryFunction = \statePoint_{0} \in \historyWindowSpace \cap
C^{1}([-\timeDelayPoint, 0], \realNumbers^{\stateDimension})$ is the \emph{initial history}.
The pair $(\statePoint, \controlPoint)$ is a \emph{solution of the controlled retarded functional
differential equation} if
\begin{equation}
  \label{eq:dde}
  \pathVelocity(\continuousTimePoint)
  = f(\historyWindowPath, \controlPoint(\continuousTimePoint))
\end{equation}
for almost every $\continuousTimePoint \in (0, +\infty)$.
\end{definition}

Conditions on $f$ under which a solution exists and is unique for a prescribed initial history are
classical \citep[Theorem~3.7]{smithIntroductionDelayDifferential2011}. That theorem applies between consecutive
discontinuities of the control, and the pieces concatenate. Such a solution is assumed below. It need not be global, which is why the statements that follow fix an interval on which it
remains bounded. The map $\continuousTimePoint \mapsto f(\historyWindowPath,
\controlPoint(\continuousTimePoint))$ is continuous outside the discontinuities of
$\controlPoint$, finitely many on every bounded interval. The solution is
$C^{1}$ outside those instants and $0$, where~\eqref{eq:dde} then holds pointwise. Its one-sided
derivatives exist at each of them. At a discontinuity of the control they differ when the jump
changes the value of $f$. At $0$ they are $\dot{\initialHistoryFunction}(0^{-})$ and
$f(\initialHistoryFunction, \controlPoint(0))$.

For $\continuousTimePoint > \timeDelayPoint$ the window is a restriction of the solution, hence
continuously differentiable on each of finitely many subintervals. For $\continuousTimePoint \leq \timeDelayPoint$ it still
contains part of $\initialHistoryFunction$, and is continuously differentiable on each of finitely
many subintervals, $\initialHistoryFunction$ being $C^{1}$.

\begin{definition}[Instantaneous cost]
\label{def:instantaneous-cost}
For a state $\bar{\statePoint} \in \realNumbers^{\stateDimension}$ and a control
$\bar{\controlPoint} \in \realNumbers^{\controlDimension}$, the instantaneous cost
$\instantaneousCost : \realNumbers^{\stateDimension} \times
\realNumbers^{\controlDimension} \to \realNumbers$ is the quadratic form
\begin{equation}
  \label{eq:cost}
  \instantaneousCost(\bar{\statePoint}, \bar{\controlPoint})
  = \bar{\statePoint}^{\transpose} \statePenaltyMatrix\, \bar{\statePoint}
  + \bar{\controlPoint}^{\transpose} \controlPenaltyMatrix\, \bar{\controlPoint},
\end{equation}
with a symmetric, positive-semi-definite state-penalty matrix $\statePenaltyMatrix \in
\symmetricMatrixSpace^{\stateDimension}$ ($\statePenaltyMatrix \succeq 0$) and a symmetric,
positive-definite control-penalty matrix $\controlPenaltyMatrix \in
\symmetricMatrixSpace^{\controlDimension}$ ($\controlPenaltyMatrix \succ 0$, that is
$\bar{\controlPoint}^{\transpose} \controlPenaltyMatrix\, \bar{\controlPoint} > 0$ for every nonzero
$\bar{\controlPoint} \in \realNumbers^{\controlDimension}$), where
$\symmetricMatrixSpace^{\stateDimension}$ denotes the symmetric
$\stateDimension \times \stateDimension$ matrices.
\end{definition}

\begin{definition}[Optimal value]
\label{def:value}
For a discount rate $\discountRate \in (0, +\infty)$, an initial segment
$\historyWindowPath \in \historyWindowSpace$ and an admissible control $\controlPoint \in \admissibleControlSpace$
--- one for which the discounted cost below is finite --- let $\statePoint$ be the solution of~\eqref{eq:dde} on
$[\continuousTimePoint, +\infty)$ driven by $\controlPoint$, whose window at time
$\continuousTimePoint$ is $\historyWindowPath$. The optimal value is the functional
\begin{equation}
  \label{eq:value}
  \valueFunctional\optimalSuperscript(\historyWindowPath)
  = \optimisationDirection_{\controlPoint \in \admissibleControlSpace}
    \int_{\continuousTimePoint}^{+\infty}
    e^{-\discountRate\,
      (\costIntegrationTimeVariable - \continuousTimePoint)}\,
    \instantaneousCost\big(\statePoint(\costIntegrationTimeVariable),
      \controlPoint(\costIntegrationTimeVariable)\big)\,
    \differentialSymbol \costIntegrationTimeVariable .
\end{equation}
\end{definition}

The whole trajectory $\statePoint$, hence the discounted cost, is determined by the
initial segment $\historyWindowPath$ through~\eqref{eq:dde}; the value
$\valueFunctional\optimalSuperscript$ is therefore a functional of the window
$\historyWindowPath$, not a function of the instantaneous state
$\statePoint(\continuousTimePoint)$ alone.

\begin{remark}
The positive-definiteness $\controlPenaltyMatrix \succ 0$ fixes a
\emph{cost-minimisation} convention, in which $\controlPenaltyMatrix \succ 0$ pairs with
the $\optimisationDirection$ in the Hamilton--Jacobi--Bellman equation below. This is the
standard linear-quadratic-regulator convention. The sign of the greedy control law is a
\emph{consequence} of this pairing, derived in the proof of Theorem~\ref{th:verification}.
The opposite convention ($\controlPenaltyMatrix \prec 0$ with $\sup$, the
reward-maximisation convention of \citet{doyaReinforcementLearningContinuous2000}) yields the identical closed form.
\end{remark}

\begin{definition}[Admissible continuation and the sliding-window update]
\label{def:tipext}
Let $w \in \historyWindowSpace$. An \emph{admissible continuation} of $w$ is a Lipschitz map
$\admissibleContinuation : [0, \tipExtensionLength_{0}] \to \realNumbers^{\stateDimension}$, for
some $\tipExtensionLength_{0} > 0$, with $\admissibleContinuation(0) = w(0)$. For
$\tipExtensionLength \in (0, \tipExtensionLength_{0}]$ the \emph{sliding-window update}
$w \slidingWindowUpdate \admissibleContinuation_{\tipExtensionLength} \in \historyWindowSpace$ is
the window of duration $\timeDelayPoint$ ending at time $\tipExtensionLength$ of the concatenation
of $w$ with $\admissibleContinuation$,
\begin{equation}
  \label{eq:slidingupdate}
  \big(w \slidingWindowUpdate
    \admissibleContinuation_{\tipExtensionLength}\big)(\windowRelativeOffset)
  = \begin{cases}
      w(\windowRelativeOffset + \tipExtensionLength),
        & \windowRelativeOffset \in [-\timeDelayPoint, -\tipExtensionLength], \\[2pt]
      \admissibleContinuation(\windowRelativeOffset + \tipExtensionLength),
        & \windowRelativeOffset \in [-\tipExtensionLength, 0] .
    \end{cases}
\end{equation}
The \emph{flat} continuation of $w$ is
$\tipExtensionPathFlat(\sigma) = w(0)$. The \emph{sloped} continuation of velocity
$\tipDirectionVector \in \realNumbers^{\stateDimension}$ is
$\tipExtensionPath(\sigma) = w(0) + \sigma\, \tipDirectionVector$.
\end{definition}

The window slides. The oldest $\tipExtensionLength$ units are dropped and the continuation is
appended. The duration therefore stays $\timeDelayPoint$, and the update is Lipschitz again, so
$\historyWindowSpace$ is closed under it. The flat continuation advances time while holding the
instantaneous state fixed; the sloped one moves the instantaneous state at constant velocity. Along
a solution of~\eqref{eq:dde} the continuation is the trajectory itself,
$\admissibleContinuation(\sigma) = \statePoint(\continuousTimePoint + \sigma)$, and then
$\historyWindowPath \slidingWindowUpdate \admissibleContinuation_{\tipExtensionLength} =
\statePoint_{\continuousTimePoint + \tipExtensionLength}$.

The class of continuations just defined is the one over which
\citet{lukoyanovHamiltonJacobiHereditary2000} and
\citet{gomoyunovMinimaxSolutionsHereditary2024} quantify.

\begin{definition}[Coinvariant derivative]
\label{def:horiz-vert}
A functional $\valueFunctional : \historyWindowSpace \to \realNumbers$ is \emph{coinvariantly
differentiable} at a window $w \in \historyWindowSpace$ if there exist a scalar
$\partial\valueFunctional(w) \in \realNumbers$ and a vector
$\gradientOperator\valueFunctional(w) \in \realNumbers^{\stateDimension}$ such that, \emph{for
every} admissible continuation $\admissibleContinuation$ of $w$
(Definition~\ref{def:tipext}),
\begin{equation}
  \label{eq:coinvariant}
  \begin{split}
  \valueFunctional\big(w \slidingWindowUpdate
    \admissibleContinuation_{\tipExtensionLength}\big)
  - \valueFunctional(w)
  &= \partial\valueFunctional(w)\, \tipExtensionLength \\
  &\quad + \big\langle \gradientOperator\valueFunctional(w),\,
      \admissibleContinuation(\tipExtensionLength)
      - \admissibleContinuation(0) \big\rangle \\
  &\quad + o_{\admissibleContinuation}(\tipExtensionLength),
  \qquad \tipExtensionLength \to 0^{+},
  \end{split}
\end{equation}
the remainder being allowed to depend on $\admissibleContinuation$ while the pair
$(\partial\valueFunctional, \gradientOperator\valueFunctional)$ is not. The scalar
$\partial\valueFunctional$ is the \emph{horizontal derivative} and the vector
$\gradientOperator\valueFunctional$ the \emph{coinvariant gradient}. If in addition
$\valueFunctional$ and both derivatives are continuous, $\valueFunctional$ is
\emph{coinvariantly smooth}.
\end{definition}

\begin{remark}
\label{rem:same-notion}
This is the coinvariant derivative of hereditary control theory, in the form of
\citet[equation~(2.1)]{lukoyanovHamiltonJacobiHereditary2000} and
\citet[Definition~7, equation~(3.6)]{gomoyunovMinimaxSolutionsHereditary2024}, written in the
fixed-duration window rather than in the growing-path representation those sources use. The two
are the same notion. Writing $\varphi(\continuousTimePoint, \statePoint(\cdot)) =
\valueFunctional(\historyWindowPath)$, a continuation of the growing path produces at
$\continuousTimePoint + \tipExtensionLength$ exactly the window
$\historyWindowPath \slidingWindowUpdate
\admissibleContinuation_{\tipExtensionLength}$, and the endpoint displacement is the same on both
sides, so~\eqref{eq:coinvariant} and their expansion are the same equation; the two classes of
continuations correspond, each restricting or extending to the other. Coinvariant differentiability at
$(\continuousTimePoint, \statePoint(\cdot))$ in their sense and at $\historyWindowPath$ in this
one are therefore equivalent, with equal pairs. Their theory transfers
in both directions, which is what the existence discussion below relies on. First, the linear term pairs
$\gradientOperator\valueFunctional$ with the \emph{endpoint displacement}
$\admissibleContinuation(\tipExtensionLength) - \admissibleContinuation(0)$, not with a velocity:
no differentiability of the continuation at the origin is required, and the definition therefore
applies to the true trajectory whatever the control. Second, the same pair must serve
\emph{every} continuation, and that invariance is what the name expresses
\citep[page~256]{gomoyunovMinimaxSolutionsHereditary2024}.
\end{remark}

\begin{lemma}[Identification by the flat and sloped continuations]
\label{lem:identification}
If $\valueFunctional$ is coinvariantly differentiable at $w$, then the pair is recovered from the
two constant-velocity continuations of Definition~\ref{def:tipext} alone:
\begin{equation}
  \label{eq:horizontal}
  \partial\valueFunctional(w)
  = \lim_{\tipExtensionLength \to 0^{+}}
    \frac{\valueFunctional(w \slidingWindowUpdate \tipExtensionPathFlat)
      - \valueFunctional(w)}{\tipExtensionLength} ,
\end{equation}
\begin{equation}
  \label{eq:vertical}
  \big\langle \gradientOperator\valueFunctional(w), \tipDirectionVector \big\rangle
  = \lim_{\tipExtensionLength \to 0^{+}}
    \frac{\valueFunctional(w \slidingWindowUpdate \tipExtensionPath)
      - \valueFunctional(w \slidingWindowUpdate \tipExtensionPathFlat)}
         {\tipExtensionLength},
  \quad \tipDirectionVector \in \realNumbers^{\stateDimension} .
\end{equation}
In particular the pair is unique.
\end{lemma}

\begin{remark}
\label{rem:functional-ito}
The functional It\^o calculus of \citet{dupireFunctionalItoCalculus2019} and
\citet{contFournie2013} builds the horizontal derivative the same way, by a flat continuation, but
the vertical one by displacing the terminal value at fixed time, a perturbation that leaves the
continuous paths and forces a c\`adl\`ag ambient space. For a functional of class $C^{1,1}$ in that
calculus the coinvariant pair coincides with its temporal and spatial derivatives
\citep[Remark~4.3]{houdreViquez2026}. Nothing below uses the correspondence: the construction here
is coinvariant throughout.
\end{remark}

\begin{definition}[Total derivative along the trajectory]
\label{def:coinvariant}
Let $(\statePoint, \controlPoint)$ be a solution of~\eqref{eq:dde} and let
$\valueFunctional : \historyWindowSpace \to \realNumbers$ be such that
$[0, +\infty) \to \realNumbers,\ \continuousTimePoint \mapsto
\valueFunctional(\historyWindowPath)$ is locally Lipschitz. It is then differentiable for almost
every $\continuousTimePoint \in (0, +\infty)$; write $\krasovskiiTotalDerivative
\valueFunctional(\historyWindowPath)$ for its derivative, the total derivative of
$\valueFunctional$ along the controlled trajectory~\eqref{eq:dde}.
\end{definition}

\begin{remark}
\label{rem:krasovskii}
\citet[Chapter~6, page~152]{kolmanovskiiAppliedTheoryFunctional1992} define
$\krasovskiiTotalDerivative \valueFunctional$ at \emph{every} point, as the upper limit
\begin{equation*}
  \limsup_{\Delta \continuousTimePoint \to 0^{+}}
  \frac{1}{\Delta \continuousTimePoint}
  \Big[ \valueFunctional\big(\statePoint_{\continuousTimePoint
      + \Delta \continuousTimePoint}\big)
    - \valueFunctional(\historyWindowPath) \Big] ,
\end{equation*}
and call it the total derivative of $\valueFunctional$ along the trajectories of the system with
control $\controlPoint$. The two agree wherever the ordinary derivative exists, which is almost
everywhere here. On the same page they observe that when $\valueFunctional$ is locally Lipschitz in
its argument, the value of $\krasovskiiTotalDerivative \valueFunctional$ at a point depends on the
control only through $\controlPoint(\continuousTimePoint^{+})$.
\end{remark}

\begin{proposition}[Decomposition along the trajectory]
\label{prop:decomp}
Let $(\statePoint, \controlPoint)$ be a solution of~\eqref{eq:dde}. Let $\valueFunctional : \historyWindowSpace \to \realNumbers$ be
coinvariantly differentiable at every $w \in \historyWindowSpace$, with
$[0, +\infty) \to \realNumbers,\ \continuousTimePoint \mapsto
\valueFunctional(\historyWindowPath)$ locally Lipschitz as in
Definition~\ref{def:coinvariant}. Then, at every $\continuousTimePoint \in (0, +\infty)$ outside the discontinuities of the
control, the right derivative of $\continuousTimePoint \mapsto
\valueFunctional(\historyWindowPath)$ exists and
\begin{equation}
  \label{eq:decomp}
  \begin{split}
  \krasovskiiTotalDerivative\valueFunctional(\historyWindowPath)
  &= \partial\valueFunctional(\historyWindowPath)
  + \big\langle \gradientOperator\valueFunctional(\historyWindowPath),\,
      \pathVelocity(\continuousTimePoint) \big\rangle \\
  &= \partial\valueFunctional(\historyWindowPath)
  + \big\langle \gradientOperator\valueFunctional(\historyWindowPath),\,
      f\big(\historyWindowPath, \controlPoint(\continuousTimePoint)\big) \big\rangle .
  \end{split}
\end{equation}
\end{proposition}

Those instants being finitely many on every bounded interval, the identity holds almost
everywhere. The control enters only the second term,
through the instantaneous velocity $\pathVelocity(\continuousTimePoint)$. The horizontal term
$\partial\valueFunctional$ is control-independent. For a coinvariantly smooth functional the
identity is \citet[Proposition~1,
equation~(3.11)]{gomoyunovMinimaxSolutionsHereditary2024}, whose proof transfers verbatim: it
instantiates the expansion along one fixed continuation, here the trajectory, which is Lipschitz
and so admissible. They also derive the Lipschitz continuity that
Definition~\ref{def:coinvariant} assumes, so under coinvariant smoothness that hypothesis is
automatic.

Proposition~\ref{prop:decomp} is what gives a meaning to the total derivative of a functional under
a control \emph{value} rather than a control \emph{function}, which is what the
Hamilton--Jacobi--Bellman equation below minimises over. Its right-hand side is defined for a
window $w \in \historyWindowSpace$ and a value $\controlPoint \in \controlSpace$ alone. Where
the context leaves no ambiguity, $\krasovskiiTotalDerivative \valueFunctional(w)$ therefore
denotes $\partial\valueFunctional(w) + \langle \gradientOperator\valueFunctional(w), f(w,
\controlPoint) \rangle$, the subscript being that value rather than a control function. The two
readings agree along a solution at $\controlPoint = \controlPoint(\continuousTimePoint)$, by
Proposition~\ref{prop:decomp}.

\begin{proposition}[Functional Hamilton--Jacobi--Bellman equation]
\label{prop:hjb}
If the optimal value $\valueFunctional\optimalSuperscript$ is coinvariantly smooth
(Definition~\ref{def:horiz-vert}), then it satisfies, in the classical sense, the stationary
discounted functional Hamilton--Jacobi--Bellman equation
\begin{equation}
  \label{eq:hjb}
  \begin{split}
  \discountRate\, \valueFunctional\optimalSuperscript(\historyWindowPath)
  &= \optimisationDirection_{\controlPoint \in \controlSpace}
    \Big\{
      \instantaneousCost(\statePoint(\continuousTimePoint), \controlPoint)
      + \krasovskiiTotalDerivative
        \valueFunctional\optimalSuperscript(\historyWindowPath)
    \Big\} \\
  &= \partial\valueFunctional\optimalSuperscript(\historyWindowPath)
    + \optimisationDirection_{\controlPoint \in \controlSpace}
    \Big\{
      \instantaneousCost(\statePoint(\continuousTimePoint), \controlPoint) \\
  &\qquad\qquad
      + \big\langle \gradientOperator\valueFunctional\optimalSuperscript(\historyWindowPath),\,
          f(\historyWindowPath, \controlPoint) \big\rangle
    \Big\} ,
  \end{split}
\end{equation}
the first line using the value-subscript convention above, the second following from it, the
horizontal term leaving the infimum because it does not depend on the control.
\end{proposition}

The finite-horizon counterpart of \eqref{eq:hjb} is
\citet[Theorem~1, page~261]{gomoyunovMinimaxSolutionsHereditary2024}, stated there for a
differential game on the growing path, of which the control problem is the one-player case.
\citet[Theorem~2.1(2)]{plaksin2020} gives it in the sliding-window representation.

\begin{remark}[On the coinvariant smoothness hypothesis]
Only the coinvariant smoothness of $\valueFunctional\optimalSuperscript$ is assumed, and it is
genuinely restrictive. The Cauchy problem for a functional Hamilton--Jacobi equation may admit no
coinvariantly smooth solution at all, and the value of a delay problem is then only a minimax
(viscosity) solution \citep[page~262]{gomoyunovMinimaxSolutionsHereditary2024}, as in
\citet{lukoyanovHamiltonJacobiHereditary2000} and \citet{plaksin2020}. The equivalence stated in
Definition~\ref{def:horiz-vert} is what makes that statement apply here.
\end{remark}

The converse (that a value satisfying~\eqref{eq:hjb} is optimal) is the verification
statement proved next. It is the deterministic, functional analogue of the classical
infinite-horizon verification theorem for controlled diffusions
\citep[Theorem~3.5.3]{pham2009}, with the coinvariant total derivative
$\krasovskiiTotalDerivative$ in place of the diffusion generator. The regularity required of the
value drops from twice continuous differentiability (needed there for It\^o's formula) to
first-order coinvariant differentiability, together
with Lipschitz continuity of $[0, +\infty) \to \realNumbers,\ \continuousTimePoint \mapsto
\valueFunctional(\historyWindowPath)$ along each trajectory, which is all the pathwise fundamental theorem of calculus needs.

\begin{proposition}[Infinite-horizon discounted verification]
\label{prop:verification}
Let $\valueFunctional : \historyWindowSpace \to \realNumbers$ be coinvariantly differentiable at
every $w \in \historyWindowSpace$. Let $[0, +\infty) \to \realNumbers,\ \continuousTimePoint
\mapsto \valueFunctional(\historyWindowPath)$ be locally Lipschitz along every admissible
trajectory (Definition~\ref{def:coinvariant}). Let it
satisfy the functional Hamilton--Jacobi--Bellman equation~\eqref{eq:hjb}, and obey the
transversality condition
\begin{equation}
  \label{eq:transversality}
  \lim_{T \to \infty} e^{-\discountRate T}\,
  \valueFunctional(\statePoint_{T}) = 0
\end{equation}
along every admissible trajectory, with $\statePoint_{T}$ the history window at time
$T$. Then $\valueFunctional = \valueFunctional\optimalSuperscript$, and any feedback attaining the
infimum in~\eqref{eq:hjb} and generating an admissible closed-loop trajectory along
which~\eqref{eq:transversality} holds is an optimal control.
\end{proposition}

Condition~\eqref{eq:transversality} is the deterministic counterpart of the stochastic
transversality conditions of \citet[(3.39)--(3.40)]{pham2009}. A finite-horizon functional verification theorem is proved in
\citet[Theorem~2, page~261]{gomoyunovMinimaxSolutionsHereditary2024} on the growing path, and in
\citet[Theorem~2.1(1)]{plaksin2020} on the sliding window. Both terminate at a boundary condition
in place of~\eqref{eq:transversality}.

\section{The parametrised value and the instantaneous-state derivative}

In this work the value is represented as a feature map on the window composed with a
differentiable output map. This composition is the sole structure the verification theorem below
requires.

\begin{definition}[Represented value\ifstandalone\else, restated\fi]
\label{def:represented}
A \emph{feature map} is a continuous
$\historyFeatureMap : \historyWindowSpace \to
\realNumbers^{\functionalCodomainDimension}$, for some
$\functionalCodomainDimension \in \naturalNumbers$; an \emph{output map} is a map
$\valueFunctionHead : \realNumbers^{\functionalCodomainDimension} \to
\realNumbers$ of class $\headRegularityClass$. The value is represented as
$\valueFunctional = \valueFunctionHead \circ \historyFeatureMap$, that is
$\valueFunctional(\historyWindowPath) =
\valueFunctionHead(\historyFeatureMap(\historyWindowPath))$.
\end{definition}

The only property the feature map must satisfy is that its response to an infinitesimal advance of
the instantaneous state --- effected by a genuine admissible continuation,
Definition~\ref{def:tipext} --- is linear in the direction of the advance. This response is the
directional derivative of $\historyFeatureMap$ in the normed space of paths
\citep{cartanCalculDifferentiel1967}. Definition~\ref{def:instderiv} makes the linear map precise.

\begin{definition}[Instantaneous-state derivative]
\label{def:instderiv}
A feature map $\historyFeatureMap$ admits an \emph{instantaneous-state derivative} at a
window $\historyWindowPath$ if there is a linear map
$\featureMapTipDerivative(\historyWindowPath) : \realNumbers^{\stateDimension} \to
\realNumbers^{\functionalCodomainDimension}$ (automatically bounded, the domain being
finite-dimensional) with, for every
$\tipDirectionVector \in \realNumbers^{\stateDimension}$,
\begin{equation}
  \label{eq:tipderiv}
  \lim_{\tipExtensionLength \to 0^{+}}
  \frac{\historyFeatureMap(\historyWindowPath \slidingWindowUpdate \tipExtensionPath)
        - \historyFeatureMap(\historyWindowPath \slidingWindowUpdate \tipExtensionPathFlat)}
       {\tipExtensionLength}
  = \featureMapTipDerivative(\historyWindowPath)\, \tipDirectionVector .
\end{equation}
\end{definition}

Let $\historyFeatureMap_{i} : \historyWindowSpace \to \realNumbers$ be the $i$-th scalar component
of $\historyFeatureMap$. The limit in~\eqref{eq:tipderiv} is the limit~\eqref{eq:vertical} of
Lemma~\ref{lem:identification} written for $\historyFeatureMap_{i}$. The $i$-th component of
$\featureMapTipDerivative(\historyWindowPath)\, \tipDirectionVector$ is therefore
$\langle \gradientOperator \historyFeatureMap_{i}(\historyWindowPath), \tipDirectionVector \rangle$
for every $\tipDirectionVector \in \realNumbers^{\stateDimension}$, and
$\featureMapTipDerivative(\historyWindowPath)$ is unique when it exists.

\begin{assumption}[Linear instantaneous-state derivative\ifstandalone\else, restated\fi]
\label{ass:instderiv}
\def\coinvariantDefinitionRef{\ref{def:horiz-vert}}\providecommand{\coinvariantDefinitionRef}{\textbf{??}}Let $w \in \historyWindowSpace$ be continuously differentiable on each of finitely many
subintervals. Each component of the feature map $\historyFeatureMap$ is coinvariantly
differentiable (Definition~\coinvariantDefinitionRef) at $w$.
 \end{assumption}

Section~\ref{sec:note-setting} establishes that regularity for the windows along a trajectory.

\begin{remark}
\label{rem:scope}
The restriction in Assumption~\ref{ass:instderiv} is not a convenience. For a sampled or a
signature feature map, the horizontal derivative $\partial\historyFeatureMap(w)$ involves the
right derivative of $w$ at fixed offsets --- at the sample points for Corollary~\ref{cor:raw}, at
$-\timeDelayPoint$ for Corollary~\ref{cor:signature}. A merely Lipschitz window is differentiable
almost everywhere, and need not be differentiable at a given
$\windowRelativeOffset \in [-\timeDelayPoint, 0]$. The reason is structural. The horizontal
derivative is the limit~\eqref{eq:horizontal} over the flat continuation alone, along which the
whole of $w$ slides, so the regularity of $w$ enters. The instantaneous-state derivative requires
nothing of the kind. The two continuations $w \slidingWindowUpdate \tipExtensionPath$ and
$w \slidingWindowUpdate \tipExtensionPathFlat$ coincide on the retained part of $w$ and differ
only on the appended segment, so no derivative of $w$ enters the difference
quotient~\eqref{eq:tipderiv}. For the sampled feature map of Corollary~\ref{cor:raw}, with
$\historyFeatureMap(w) = \big(w(\windowRelativeOffset_{j})\big)_{j=0}^{m}$ and
$\tipExtensionLength < \lvert \windowRelativeOffset_{j} \rvert$,
\begin{equation}
  \label{eq:scope-horizontal}
  \frac{\historyFeatureMap(w \slidingWindowUpdate \tipExtensionPathFlat)_{j}
        - \historyFeatureMap(w)_{j}}{\tipExtensionLength}
  = \frac{w(\windowRelativeOffset_{j} + \tipExtensionLength)
          - w(\windowRelativeOffset_{j})}{\tipExtensionLength},
  \quad j \geq 1,
\end{equation}
with limit $\dot{w}(\windowRelativeOffset_{j}^{+})$, whereas
\begin{equation}
  \label{eq:scope-vertical}
  \frac{\historyFeatureMap(w \slidingWindowUpdate \tipExtensionPath)_{j}
        - \historyFeatureMap(w \slidingWindowUpdate \tipExtensionPathFlat)_{j}}
       {\tipExtensionLength}
  = \begin{cases} \tipDirectionVector, & j = 0, \\ 0, & j \geq 1, \end{cases}
\end{equation}
the two continuations agreeing at every $j \geq 1$. So
$\partial\historyFeatureMap(w) = \big(0, \dot{w}(\windowRelativeOffset_{1}^{+}), \dots,
\dot{w}(\windowRelativeOffset_{m}^{+})\big)$ needs a right derivative of $w$ at each
$\windowRelativeOffset_{j}$, and
$\featureMapTipDerivative(w)\, \tipDirectionVector = (\tipDirectionVector, 0, \dots, 0)$ needs
none. The horizontal derivative may therefore fail to exist at a window where
$\featureMapTipDerivative(w)$ still exists. The windows along a trajectory are continuously
differentiable on each of finitely many subintervals (Section~\ref{sec:note-setting}), so
Assumption~\ref{ass:instderiv} holds at every window at which
Theorem~\ref{th:verification} is invoked.
\end{remark}

\begin{lemma}[Instantaneous-state isolation]
\label{lem:isolation}
Let $\valueFunctional = \valueFunctionHead \circ \historyFeatureMap$ with
$\valueFunctionHead \in \headRegularityClass$ and $\historyFeatureMap$ admitting a
linear instantaneous-state derivative $\featureMapTipDerivative$
(Assumption~\ref{ass:instderiv}). Then, at every $\continuousTimePoint \in (0, +\infty)$
outside the discontinuities of the control,
\begin{equation}
  \label{eq:luv}
  \krasovskiiTotalDerivative \valueFunctional(\historyWindowPath)
  = \gradientOperator\valueFunctionHead(\historyFeatureMap(\historyWindowPath))
    ^{\transpose}
    \Big[
      \partial\historyFeatureMap(\historyWindowPath)
      + \featureMapTipDerivative(\historyWindowPath)\,
        \pathVelocity(\continuousTimePoint)
    \Big],
\end{equation}
where $\partial\historyFeatureMap(\historyWindowPath)$ is the horizontal (control-independent) derivative of
$\historyFeatureMap$ (Definition~\ref{def:horiz-vert}), independent of the control
$\controlPoint$.
\end{lemma}

\section{The greedy control in closed form}

Up to this point the dynamics~\eqref{eq:dde} are general: the coinvariant decomposition
(Proposition~\ref{prop:decomp}) and the instantaneous-state isolation
(Lemma~\ref{lem:isolation}) need no structure on $f$. Extracting the greedy control in closed
form is what requires the \emph{control-affine} case: assume
\begin{equation}
  \label{eq:control-affine}
  f(\historyWindowPath, \controlPoint)
  = \continuousDynamicsOperator(\historyWindowPath)
  + \controlInputMatrix(\historyWindowPath)\,\controlPoint,
\end{equation}
with drift $\continuousDynamicsOperator : \historyWindowSpace \to
\realNumbers^{\stateDimension}$ and input operator $\controlInputMatrix : \historyWindowSpace
\to \realNumbers^{\stateDimension \times \controlDimension}$, both of class $C^{1}$, so that the
control enters the instantaneous-state velocity linearly, and the instantaneous cost is the quadratic
form of Definition~\ref{def:value}.

\begin{theorem}[Representation-agnostic verification\ifstandalone\else, restated\fi]
\label{th:verification}
Consider a control-affine delay system with quadratic control cost
($\controlPenaltyMatrix \succ 0$), and a trajectory of it. Let the value be represented as
$\valueFunctional = \valueFunctionHead \circ \historyFeatureMap$, with output map
$\valueFunctionHead \in \headRegularityClass$ and feature map $\historyFeatureMap$ each of
whose components is coinvariantly differentiable, with linear instantaneous-state derivative
$\featureMapTipDerivative$, and let
$\valueFunctional$ satisfy the functional Hamilton--Jacobi--Bellman equation. At each time
$\continuousTimePoint \in (0, +\infty)$ outside the discontinuities of the control, with
$\historyWindowPath$ the history window and
$\statePoint(\continuousTimePoint) = \historyWindowPath(0)$ the instantaneous state, the
greedy control
\begin{equation}
  \controlPoint\optimalSuperscript(\continuousTimePoint)
  = \arg\optimisationDirection_{\controlPoint \in \controlSpace}
    \Big\{
      \instantaneousCost(\statePoint(\continuousTimePoint), \controlPoint)
      + \krasovskiiTotalDerivative \valueFunctional(\historyWindowPath)
    \Big\}
\end{equation}
is unique and given in closed form by
\begin{equation}
  \label{eq:conclusion}
  \controlPoint\optimalSuperscript(\continuousTimePoint) = \greedyControlLawClosedForm .
\end{equation}
When $\valueFunctional = \valueFunctional\optimalSuperscript$ and the transversality condition
$\lim_{T \to \infty} e^{-\discountRate T}\, \valueFunctional(\statePoint_{T}) = 0$ holds along the
trajectory ($\statePoint_{T}$ the history window at time $T$),
$\controlPoint\optimalSuperscript$ is optimal.
 \end{theorem}

\begin{remark}
The conclusion factorises through the instantaneous-state derivative
$\featureMapTipDerivative(\historyWindowPath)$ and the output-map gradient
$\gradientOperator\valueFunctionHead$. The feature map contributes only the linear
map $\featureMapTipDerivative$, and the output map only the gradient
$\gradientOperator\valueFunctionHead$, one automatic-differentiation evaluation.
No hypothesis on $\historyFeatureMap$ beyond Assumption~\ref{ass:instderiv} enters, which
is what makes the statement representation-agnostic.
\end{remark}

\section{Three instantiations}\label{sec:note-instantiations}

Each representation is an instance of Theorem~\ref{th:verification}, obtained by
computing its instantaneous-state derivative $\featureMapTipDerivative$.

\begin{corollary}[Markovian features; Doya~2000\ifstandalone\else, restated\fi]
\label{cor:markovian}
Let $\historyFeatureMap$ be evaluation at the instantaneous state,
$\historyFeatureMap(\historyWindowPath) = \historyWindowPath(0) =
\statePoint(\continuousTimePoint)$. Its instantaneous-state derivative is the identity,
\begin{equation}
  \label{eq:tipderiv-markovian}
  \featureMapTipDerivative(\historyWindowPath) = \identityOperator,
\end{equation}
and Theorem~\ref{th:verification} reduces to the value-gradient control law of
\citet[Equation~22]{doyaReinforcementLearningContinuous2000} for the Markovian problem,
\begin{equation*}
  \controlPoint\optimalSuperscript = \greedyControlLawSign \tfrac{1}{2}
  \controlPenaltyMatrix^{-1}
  \controlInputMatrix(\statePoint(\continuousTimePoint))^{\transpose}
  \gradientOperator\valueFunctionHead(\statePoint(\continuousTimePoint)).
\end{equation*}
\end{corollary}

\begin{corollary}[Discretised history window\ifstandalone\else, restated\fi]
\label{cor:raw}
Fix a grid $0 = \windowRelativeOffset_{0} > \windowRelativeOffset_{1} > \cdots >
\windowRelativeOffset_{m} = -\timeDelayPoint$ and let $\historyFeatureMap(\historyWindowPath)
= \big(\statePoint(\continuousTimePoint + \windowRelativeOffset_{j})\big)_{j=0}^{m} \in
\realNumbers^{(m+1)\stateDimension}$ collect the sampled states. Its instantaneous-state
derivative injects the direction into the most recent sample point,
\begin{equation}
  \label{eq:tipderiv-raw}
  \featureMapTipDerivative(\historyWindowPath)\, \tipDirectionVector = (\tipDirectionVector, 0, \dots, 0),
\end{equation}
so Theorem~\ref{th:verification} returns the greedy control from the output-map
gradient at that sample point alone, $\gradientOperator_{\windowRelativeOffset_{0}}\valueFunctionHead$,
the remaining sample points control-independent under~\eqref{eq:luv}.
\end{corollary}

\begin{definition}[Path augmentation]
\label{def:augmentation}
The \emph{augmentation} of a finite-$1$-variation path
$y : [a, b] \to \realNumbers^{\stateDimension}$ is the path $\widetilde{y} :
[a, b] \to \realNumbers^{2\stateDimension + 1}$ whose coordinates are the state, the parameter
and the basepoint,
\begin{equation}
  \label{eq:augdef}
  \widetilde{y}(\windowRelativeOffset)
  = \Big(y(\windowRelativeOffset),\ \windowRelativeOffset,\
        \tfrac{y(a)}{b - a}\,\windowRelativeOffset\Big),
  \qquad \windowRelativeOffset \in [a, b] .
\end{equation}
The parameter coordinate breaks reparametrisation invariance, and the basepoint coordinate
$\tfrac{y(a)}{b-a}\windowRelativeOffset$ retains the initial value $y(a)$, breaking
translation invariance \citep{arribasDerivativesPricingUsing2018}. When a path $y$ on $[a, b]$ is
continued by a segment $\zeta$ on $[b, c]$ and both are augmented with the \emph{same} basepoint
and total length --- which is the case for the retained piece and the appended piece of one
sliding-window update, both being read off the updated window --- the augmentation of the
concatenation is the concatenation of the augmentations, so Chen's identity factorises the
signature exactly,
\begin{equation}
  \label{eq:augchen}
  \pathSignature(\widetilde{y \pathConcatenation \zeta})
  = \pathSignature(\widetilde{y}) \tensorProduct \pathSignature(\widetilde{\zeta}) ,
\end{equation}
prefix and segment both carrying the basepoint slope of the window they jointly form. The
factorisation is used below only in this form, between the two pieces of a single update; no
identity relating the signatures of two \emph{different} windows is invoked.
\end{definition}

\begin{corollary}[Path signature\ifstandalone\else, restated\fi]
\label{cor:signature}
Let $\historyFeatureMap(\historyWindowPath) =
\pathSignature^{\signatureTruncationDepth}(\timeAugmentedPath)$ be the
depth-$\signatureTruncationDepth$ truncated signature
\citep{frizMultidimensionalStochasticProcesses} of the augmented window $\timeAugmentedPath$
(Definition~\ref{def:augmentation}). Then the instantaneous-state (vertical) derivative
injects the velocity into the state tensors of $\timeAugmentedPath$, with zero time-rate and
zero basepoint-rate,
\begin{equation}
  \label{eq:sigtipderiv}
  \featureMapTipDerivative(\historyWindowPath)\, \tipDirectionVector
  = \slidingWindowSignature \tensorProduct (\tipDirectionVector, 0, 0),
\end{equation}
the horizontal derivative $\partial\historyFeatureMap(\historyWindowPath)$ (the flat
continuation) being control-independent. The control enters only the state channel, so
Theorem~\ref{th:verification} returns
\begin{equation*}
  \controlPoint\optimalSuperscript = \greedyControlLawSign \tfrac{1}{2}
  \controlPenaltyMatrix^{-1}
  \controlInputMatrix(\historyWindowPath)^{\transpose}
  \featureMapTipDerivative(\historyWindowPath)^{\transpose}
  \gradientOperator\valueFunctionHead(\historyFeatureMap(\historyWindowPath)),
\end{equation*}
with the instantaneous-state derivative $\featureMapTipDerivative(\historyWindowPath)$ the
linear map of~\eqref{eq:sigtipderiv}.
\end{corollary}

\ifstandalone\appendix\fi
\begin{remark}
\label{rem:lipschitz-holds}
The hypothesis of Definition~\ref{def:coinvariant} holds for each of the three representations.

Fix a compact time interval on which the solution remains bounded, together with the
$\timeDelayPoint$ units preceding it. The solution is $L$-Lipschitz there, so
$\lVert \statePoint_{\continuousTimePoint + h} - \historyWindowPath \rVert_{\infty} \leq L h$, and
the windows visited form a compact set for the uniform norm, bounded and Lipschitz with a common
constant. On that set each feature map is Lipschitz for the uniform norm.

(i) The Markovian map is evaluation at the instantaneous state, and is $1$-Lipschitz. (ii) The
sampled map is evaluation at finitely many offsets, and is likewise $1$-Lipschitz. (iii) The
signature map composes the augmentation, which is Lipschitz and leaves the $1$-variation bounded,
with the truncated signature, which is Lipschitz there, each of its levels being an iterated
integral of paths of uniformly bounded variation.

The output map is $\headRegularityClass$, hence locally Lipschitz, and the composition
$\continuousTimePoint \mapsto \valueFunctional(\historyWindowPath)$ is therefore locally Lipschitz.
\end{remark}

\section{Proofs}\label{sec:note-proofs}

\begin{proof}[Proof of Lemma~\ref{lem:identification}]
Both continuations are admissible. The flat one $\tipExtensionPathFlat(\sigma) = w(0)$ is constant,
hence Lipschitz, and takes the value $w(0)$ at $\sigma = 0$; the sloped one
$\tipExtensionPath(\sigma) = w(0) + \sigma \tipDirectionVector$ is
$\lVert \tipDirectionVector \rVert$-Lipschitz and takes the same value there. The expansion
of Definition~\ref{def:horiz-vert} therefore applies to each.

The flat continuation has endpoint displacement
$\tipExtensionPathFlat(\tipExtensionLength) - \tipExtensionPathFlat(0) = 0$, so its expansion
retains only the horizontal term,
\begin{equation}
  \label{eq:idflat}
  \valueFunctional\big(w \slidingWindowUpdate \tipExtensionPathFlat\big)
  - \valueFunctional(w)
  = \partial\valueFunctional(w)\, \tipExtensionLength
    + o_{\tipExtensionPathFlat}(\tipExtensionLength) .
\end{equation}
Dividing by $\tipExtensionLength$ and letting $\tipExtensionLength \to 0^{+}$
gives~\eqref{eq:horizontal}.

The sloped continuation has endpoint displacement
$\tipExtensionPath(\tipExtensionLength) - \tipExtensionPath(0) = \tipExtensionLength\,
\tipDirectionVector$, so its expansion reads
\begin{equation}
  \label{eq:idsloped}
  \valueFunctional\big(w \slidingWindowUpdate \tipExtensionPath\big)
  - \valueFunctional(w)
  = \partial\valueFunctional(w)\, \tipExtensionLength
    + \tipExtensionLength \big\langle \gradientOperator\valueFunctional(w),
        \tipDirectionVector \big\rangle
    + o_{\tipExtensionPath}(\tipExtensionLength) .
\end{equation}
Subtracting~\eqref{eq:idflat} from~\eqref{eq:idsloped} cancels $\valueFunctional(w)$ and the
horizontal term,
\begin{equation*}
  \valueFunctional\big(w \slidingWindowUpdate \tipExtensionPath\big)
  - \valueFunctional\big(w \slidingWindowUpdate \tipExtensionPathFlat\big)
  = \tipExtensionLength \big\langle \gradientOperator\valueFunctional(w),
      \tipDirectionVector \big\rangle
    + o_{\tipExtensionPath}(\tipExtensionLength)
    - o_{\tipExtensionPathFlat}(\tipExtensionLength) .
\end{equation*}
The two remainders are distinct, each depending on its own continuation, but both are
$o(\tipExtensionLength)$, hence so is their difference. Dividing and letting
$\tipExtensionLength \to 0^{+}$ gives~\eqref{eq:vertical}.

Uniqueness follows. Equation~\eqref{eq:horizontal} determines
$\partial\valueFunctional(w)$, and~\eqref{eq:vertical} determines
$\langle \gradientOperator\valueFunctional(w), \tipDirectionVector \rangle$ for every
$\tipDirectionVector \in \realNumbers^{\stateDimension}$; letting $\tipDirectionVector$ run over a
basis of $\realNumbers^{\stateDimension}$ determines $\gradientOperator\valueFunctional(w)$.
\end{proof}

\begin{proof}[Proof of Proposition~\ref{prop:decomp}]
The trajectory is its own admissible continuation. Fix $\continuousTimePoint$ and let
$\admissibleContinuation(\sigma) = \statePoint(\continuousTimePoint + \sigma)$, which is Lipschitz
with $\admissibleContinuation(0) = \historyWindowPath(0)$, so it is an admissible
continuation of $\historyWindowPath$; by Definition~\ref{def:tipext},
$\historyWindowPath \slidingWindowUpdate \admissibleContinuation_{\tipExtensionLength} =
\statePoint_{\continuousTimePoint + \tipExtensionLength}$. Applying~\eqref{eq:coinvariant} to this
continuation,
\begin{equation*}
  \begin{split}
  \valueFunctional(\statePoint_{\continuousTimePoint + \tipExtensionLength})
  - \valueFunctional(\historyWindowPath)
  &= \partial\valueFunctional(\historyWindowPath)\, \tipExtensionLength \\
  &\quad + \big\langle \gradientOperator\valueFunctional(\historyWindowPath),\,
      \statePoint(\continuousTimePoint + \tipExtensionLength)
      - \statePoint(\continuousTimePoint) \big\rangle
  + o(\tipExtensionLength).
  \end{split}
\end{equation*}
Divide by $\tipExtensionLength$ and let $\tipExtensionLength \to 0^{+}$. The first term is already
linear in $\tipExtensionLength$; in the second,
$\statePoint(\continuousTimePoint + \tipExtensionLength) - \statePoint(\continuousTimePoint) =
\tipExtensionLength\, \pathVelocity(\continuousTimePoint) + o(\tipExtensionLength)$, the
velocity existing at such a $\continuousTimePoint$. This gives~\eqref{eq:decomp}. Where $\continuousTimePoint \mapsto
\valueFunctional(\historyWindowPath)$ is differentiable --- almost everywhere, by
Definition~\ref{def:coinvariant} --- the two-sided derivative agrees with it. The control appears
only in $\pathVelocity(\continuousTimePoint)$ through~\eqref{eq:dde}, hence only in the second
term.
\end{proof}

\begin{proof}[Proof of Proposition~\ref{prop:hjb}]
By the classical dynamic programming principle for the discounted problem, for every
$h > 0$,
\begin{equation}
  \label{eq:dpp}
  \begin{split}
  \valueFunctional\optimalSuperscript(\historyWindowPath)
  = \optimisationDirection_{\controlPoint \in \admissibleControlSpace}
    \Big\{ &
      \int_{\continuousTimePoint}^{\continuousTimePoint + h}
      e^{-\discountRate(\costIntegrationTimeVariable - \continuousTimePoint)}
      \instantaneousCost\big(\statePoint(\costIntegrationTimeVariable),
        \controlPoint(\costIntegrationTimeVariable)\big)\,
      \differentialSymbol\costIntegrationTimeVariable \\
      & + e^{-\discountRate h}\,
        \valueFunctional\optimalSuperscript(\statePoint_{\continuousTimePoint + h})
    \Big\},
  \end{split}
\end{equation}
$\statePoint_{\continuousTimePoint + h}$ denoting the window at time
$\continuousTimePoint + h$. Fix a constant control $\controlPoint \in \controlSpace$ on
$[\continuousTimePoint, \continuousTimePoint + h]$. The bracket in~\eqref{eq:dpp} then
upper-bounds the infimum, so
\begin{equation*}
  \valueFunctional\optimalSuperscript(\historyWindowPath)
  \leq \int_{\continuousTimePoint}^{\continuousTimePoint + h}
    e^{-\discountRate(\costIntegrationTimeVariable - \continuousTimePoint)}
    \instantaneousCost(\statePoint(\costIntegrationTimeVariable), \controlPoint)\,
    \differentialSymbol\costIntegrationTimeVariable
    + e^{-\discountRate h}\,
      \valueFunctional\optimalSuperscript(\statePoint_{\continuousTimePoint + h}).
\end{equation*}
Subtracting $\valueFunctional\optimalSuperscript(\historyWindowPath)$, dividing by $h$ and
letting $h \to 0^{+}$ leaves two limits. The integral term tends to
$\instantaneousCost(\statePoint(\continuousTimePoint), \controlPoint)$ by continuity of the
cost. For the second term, split off the discount factor,
\begin{multline*}
  \frac{1}{h}\Big[
    e^{-\discountRate h}\,
      \valueFunctional\optimalSuperscript(\statePoint_{\continuousTimePoint + h})
    - \valueFunctional\optimalSuperscript(\historyWindowPath) \Big] \\
  = e^{-\discountRate h}\,
    \frac{\valueFunctional\optimalSuperscript(\statePoint_{\continuousTimePoint + h})
      - \valueFunctional\optimalSuperscript(\historyWindowPath)}{h} \\
  + \frac{e^{-\discountRate h} - 1}{h}\,
    \valueFunctional\optimalSuperscript(\historyWindowPath).
\end{multline*}
As $h \to 0^{+}$,
\begin{equation*}
  \frac{1}{h}\Big[
    e^{-\discountRate h}\,
      \valueFunctional\optimalSuperscript(\statePoint_{\continuousTimePoint + h})
    - \valueFunctional\optimalSuperscript(\historyWindowPath) \Big]
  \longrightarrow
  \krasovskiiTotalDerivative \valueFunctional\optimalSuperscript(\historyWindowPath)
  - \discountRate\, \valueFunctional\optimalSuperscript(\historyWindowPath).
\end{equation*}
Hence $\instantaneousCost(\statePoint(\continuousTimePoint), \controlPoint) +
\krasovskiiTotalDerivative \valueFunctional\optimalSuperscript(\historyWindowPath) \geq
\discountRate\, \valueFunctional\optimalSuperscript(\historyWindowPath)$ for every
$\controlPoint \in \controlSpace$, so the infimum in~\eqref{eq:hjb} is not less than its
left-hand side. The reverse inequality uses a near-optimal control. For each $\epsilon > 0$ and each $h > 0$, by
the definition of the infimum there is a control whose bracket in~\eqref{eq:dpp} is at most
$\valueFunctional\optimalSuperscript(\historyWindowPath) + \epsilon h$. Subtracting
$\valueFunctional\optimalSuperscript(\historyWindowPath)$, dividing by $h$, taking the limit
inferior as $h \to 0^{+}$ (the instantaneous cost and the trajectory being continuous), and letting
$\epsilon \to 0$ makes $\discountRate\, \valueFunctional\optimalSuperscript(\historyWindowPath)$
no smaller than the infimum in~\eqref{eq:hjb}. Together with the inequality already
established, this gives~\eqref{eq:hjb}.
\end{proof}

\begin{proof}[Proof of Proposition~\ref{prop:verification}]
Let $(\statePoint, \controlPoint)$ be a solution of~\eqref{eq:dde} with $\controlPoint$
admissible, and write $\historyWindowPath$ for its window at
$\continuousTimePoint \in [0, +\infty)$. By definition, $\krasovskiiTotalDerivative
\valueFunctional(\historyWindowPath)$ is the total derivative of the map
$\continuousTimePoint \mapsto \valueFunctional(\historyWindowPath)$ along this trajectory. That map
is locally Lipschitz by hypothesis (Definition~\ref{def:coinvariant}), hence absolutely
continuous, so $\tfrac{\differentialSymbol}{\differentialSymbol \continuousTimePoint}
\valueFunctional(\historyWindowPath) = \krasovskiiTotalDerivative
\valueFunctional(\historyWindowPath)$ for almost every $\continuousTimePoint$. Applying the product rule to $e^{-\discountRate
\continuousTimePoint}\, \valueFunctional(\historyWindowPath)$,
\begin{equation}
  \label{eq:fundamental}
  \begin{split}
  \frac{\differentialSymbol}{\differentialSymbol \continuousTimePoint}
  \Big[ e^{-\discountRate \continuousTimePoint}\,
        \valueFunctional(\historyWindowPath) \Big]
  &= -\discountRate\, e^{-\discountRate \continuousTimePoint}\,
      \valueFunctional(\historyWindowPath)
    + e^{-\discountRate \continuousTimePoint}\,
      \krasovskiiTotalDerivative \valueFunctional(\historyWindowPath) \\
  &= e^{-\discountRate \continuousTimePoint}
    \Big[ \krasovskiiTotalDerivative \valueFunctional(\historyWindowPath)
          - \discountRate \valueFunctional(\historyWindowPath) \Big].
  \end{split}
\end{equation}

The Hamilton--Jacobi--Bellman equation~\eqref{eq:hjb} states $\discountRate
\valueFunctional(\historyWindowPath) = \optimisationDirection_{\controlPoint} \{
\instantaneousCost(\statePoint(\continuousTimePoint), \controlPoint) +
\krasovskiiTotalDerivative \valueFunctional(\historyWindowPath) \}$. In particular, the
value $\controlPoint(\continuousTimePoint)$ actually applied at time
$\continuousTimePoint$ cannot fall below the infimum, so
\begin{equation}
  \label{eq:hjb-ineq}
  \begin{gathered}
  \instantaneousCost(\statePoint(\continuousTimePoint), \controlPoint(\continuousTimePoint))
  + \krasovskiiTotalDerivative \valueFunctional(\historyWindowPath)
  \ge \discountRate \valueFunctional(\historyWindowPath), \\
  \text{that is}\qquad
  \krasovskiiTotalDerivative \valueFunctional(\historyWindowPath)
  - \discountRate \valueFunctional(\historyWindowPath)
  \ge - \instantaneousCost(\statePoint(\continuousTimePoint),
        \controlPoint(\continuousTimePoint)),
  \end{gathered}
\end{equation}
with equality precisely when $\controlPoint(\continuousTimePoint)$ attains the
infimum in~\eqref{eq:hjb}. Substituting~\eqref{eq:hjb-ineq}
into~\eqref{eq:fundamental},
\begin{equation*}
  \frac{\differentialSymbol}{\differentialSymbol \continuousTimePoint}
  \Big[ e^{-\discountRate \continuousTimePoint}\,
        \valueFunctional(\historyWindowPath) \Big]
  \ge - e^{-\discountRate \continuousTimePoint}\,
        \instantaneousCost(\statePoint(\continuousTimePoint),
        \controlPoint(\continuousTimePoint)).
\end{equation*}
Integrating this over $[\continuousTimePoint, T]$ for $T > \continuousTimePoint$, the
left-hand side telescopes by the fundamental theorem of calculus, giving
\begin{equation*}
  e^{-\discountRate T}\, \valueFunctional(\statePoint_{T})
  - e^{-\discountRate \continuousTimePoint}\,
    \valueFunctional(\historyWindowPath)
  \ge - \int_{\continuousTimePoint}^{T}
    e^{-\discountRate \costIntegrationTimeVariable}\,
    \instantaneousCost(\statePoint(\costIntegrationTimeVariable),
    \controlPoint(\costIntegrationTimeVariable))\,
    \differentialSymbol \costIntegrationTimeVariable ,
\end{equation*}
where $\statePoint_{T}$ is the history window at time $T$. Multiplying by
$e^{\discountRate \continuousTimePoint}$ and rearranging,
\begin{equation}
  \label{eq:verif-lower}
  \valueFunctional(\historyWindowPath)
  \le \int_{\continuousTimePoint}^{T}
    e^{-\discountRate(\costIntegrationTimeVariable -
    \continuousTimePoint)}\,
    \instantaneousCost(\statePoint(\costIntegrationTimeVariable),
    \controlPoint(\costIntegrationTimeVariable))\,
    \differentialSymbol \costIntegrationTimeVariable
  + e^{-\discountRate(T - \continuousTimePoint)}\,
    \valueFunctional(\statePoint_{T}) .
\end{equation}
Letting $T \to \infty$, the last term of~\eqref{eq:verif-lower} vanishes by the
transversality condition~\eqref{eq:transversality}, and the integral converges to the
discounted cost of the control $\controlPoint$:
\begin{equation*}
  \valueFunctional(\historyWindowPath)
  \le \int_{\continuousTimePoint}^{\infty}
    e^{-\discountRate(\costIntegrationTimeVariable -
    \continuousTimePoint)}\,
    \instantaneousCost(\statePoint(\costIntegrationTimeVariable),
    \controlPoint(\costIntegrationTimeVariable))\,
    \differentialSymbol \costIntegrationTimeVariable .
\end{equation*}
The admissible control $\controlPoint$ was arbitrary, and the right-hand side is
its cost. Taking the infimum over admissible controls therefore gives $\valueFunctional \le
\valueFunctional\optimalSuperscript$, by the definition of $\valueFunctional\optimalSuperscript$.

For the reverse inequality, let $\controlPoint\optimalSuperscript$ be the feedback
attaining the infimum in~\eqref{eq:hjb} at each instant. Along its trajectory the
inequality~\eqref{eq:hjb-ineq} holds with equality, so every inequality in the chain
leading to~\eqref{eq:verif-lower} is an equality. Passing to the limit as before yields
$\valueFunctional(\historyWindowPath)$ equal to the cost of
$\controlPoint\optimalSuperscript$, which is at least
$\valueFunctional\optimalSuperscript(\historyWindowPath)$. Hence $\valueFunctional \ge
\valueFunctional\optimalSuperscript$, and with the previous inequality $\valueFunctional
= \valueFunctional\optimalSuperscript$. The feedback $\controlPoint\optimalSuperscript$
attains the optimal value and is therefore an optimal control.
\end{proof}

\begin{proof}[Proof of Lemma~\ref{lem:isolation}]
By the Decomposition Proposition~\ref{prop:decomp}, applied to each component of
$\historyFeatureMap$, the total derivative of the feature map splits as
\begin{equation*}
  \krasovskiiTotalDerivative \historyFeatureMap(\historyWindowPath)
  = \partial\historyFeatureMap(\historyWindowPath)
  + \featureMapTipDerivative(\historyWindowPath)\, \pathVelocity(\continuousTimePoint),
\end{equation*}
its horizontal part $\partial\historyFeatureMap(\historyWindowPath)$ control-independent. The
vertical part is the instantaneous-state derivative
$\featureMapTipDerivative(\historyWindowPath)$ (Definition~\ref{def:instderiv}), which injects
the velocity $\pathVelocity(\continuousTimePoint)$. Since the output map
$\valueFunctionHead \in \headRegularityClass$ is differentiable, the chain rule gives
$\krasovskiiTotalDerivative \valueFunctional(\historyWindowPath) =
\gradientOperator\valueFunctionHead(\historyFeatureMap(\historyWindowPath))^{\transpose}
\krasovskiiTotalDerivative \historyFeatureMap(\historyWindowPath)$, which
is~\eqref{eq:luv}.
\end{proof}

\begin{proof}[Proof of Theorem~\ref{th:verification}]
By Lemma~\ref{lem:isolation}, $\krasovskiiTotalDerivative \valueFunctional(\historyWindowPath)
= \gradientOperator\valueFunctionHead(\historyFeatureMap(\historyWindowPath))^{\transpose}
[\partial\historyFeatureMap(\historyWindowPath) + \featureMapTipDerivative(\historyWindowPath)\,
\pathVelocity(\continuousTimePoint)]$. Substituting the control-affine
delay system~\eqref{eq:dde}, $\pathVelocity(\continuousTimePoint) =
\continuousDynamicsOperator(\historyWindowPath) +
\controlInputMatrix(\historyWindowPath)\, \controlPoint$,
\begin{equation}
  \begin{split}
  \krasovskiiTotalDerivative \valueFunctional(\historyWindowPath)
  &= \gradientOperator\valueFunctionHead(\historyFeatureMap(\historyWindowPath))
    ^{\transpose}
    \Big[
      \partial\historyFeatureMap(\historyWindowPath) \\
  &\qquad
      + \featureMapTipDerivative(\historyWindowPath)
        \big(\continuousDynamicsOperator(\historyWindowPath)
             + \controlInputMatrix(\historyWindowPath)\, \controlPoint\big)
    \Big] .
  \end{split}
\end{equation}
The control $\controlPoint$ appears only in the single term
$\gradientOperator\valueFunctionHead^{\transpose}\, \featureMapTipDerivative\,
\controlInputMatrix\, \controlPoint$. The horizontal term $\partial\historyFeatureMap$ and the term
$\featureMapTipDerivative \continuousDynamicsOperator$ are control-independent, as is the
state cost $\statePoint(\continuousTimePoint)^{\transpose} \statePenaltyMatrix\,
\statePoint(\continuousTimePoint)$ in the cost. Since none of these affects the
location of the minimiser in~\eqref{eq:hjb}, the greedy control minimises the
control-dependent part alone,
\begin{equation}
  \label{eq:control-objective}
  h(\controlPoint)
  = \controlPoint^{\transpose} \controlPenaltyMatrix\, \controlPoint
  + \gradientOperator\valueFunctionHead(\historyFeatureMap(\historyWindowPath))
    ^{\transpose}
    \featureMapTipDerivative(\historyWindowPath)\,
    \controlInputMatrix(\historyWindowPath)\, \controlPoint .
\end{equation}
This is a quadratic form in $\controlPoint$ with Hessian $2\controlPenaltyMatrix$. As
$\controlPenaltyMatrix \succ 0$ (Definition~\ref{def:value}), the Hessian is
positive definite, so $h$ is strictly convex. The instantaneous control is
unconstrained ($\controlPoint \in \realNumbers^{\controlDimension}$), so $h$ admits a unique
minimiser, attained at the interior stationary point where its gradient vanishes,
\begin{equation}
  \gradientOperator_{\controlPoint} h(\controlPoint)
  = 2\, \controlPenaltyMatrix\, \controlPoint
  + \controlInputMatrix(\historyWindowPath)^{\transpose}
    \featureMapTipDerivative(\historyWindowPath)^{\transpose}
    \gradientOperator\valueFunctionHead(\historyFeatureMap(\historyWindowPath))
  = 0 .
\end{equation}
As $\controlPenaltyMatrix \succ 0$ is invertible, solving this stationarity equation for
$\controlPoint$ yields the closed form~\eqref{eq:conclusion}, the factor $-\tfrac{1}{2}$
coming from the Hessian $2\controlPenaltyMatrix$. The minimiser is unique because that
Hessian is positive definite.

Finally, suppose $\valueFunctional = \valueFunctional\optimalSuperscript$. Then
$\valueFunctional$ satisfies the Hamilton--Jacobi--Bellman equation~\eqref{eq:hjb} and,
by hypothesis, the transversality condition~\eqref{eq:transversality}.
Proposition~\ref{prop:verification} therefore applies, and the feedback attaining the infimum
in~\eqref{eq:hjb} (which is exactly $\controlPoint\optimalSuperscript$) is an
optimal control.
\end{proof}

\begin{proof}[Proof of Corollary~\ref{cor:markovian}]
Evaluation at the instantaneous state reads the endpoint of the window, so for \emph{any}
admissible continuation $\admissibleContinuation$,
$\historyFeatureMap(\historyWindowPath \slidingWindowUpdate
\admissibleContinuation_{\tipExtensionLength}) =
\admissibleContinuation(\tipExtensionLength)$, and~\eqref{eq:coinvariant} holds with
$\partial\historyFeatureMap = 0$, $\featureMapTipDerivative = \identityOperator$ and remainder
identically zero. This feature map therefore satisfies Assumption~\ref{ass:instderiv} at every
$\historyWindowPath \in \historyWindowSpace$, without the differentiability restriction the
other two representations need. Specialising to the two continuations of
Lemma~\ref{lem:identification}, the sloped one advances the instantaneous state to
$\statePoint(\continuousTimePoint) + \tipExtensionLength\, \tipDirectionVector$ while the flat one
holds it at $\statePoint(\continuousTimePoint)$, so by~\eqref{eq:tipderiv},
\begin{equation*}
  \featureMapTipDerivative(\historyWindowPath)\, \tipDirectionVector
  = \lim_{\tipExtensionLength \to 0^{+}}
    \frac{\big(\statePoint(\continuousTimePoint)
      + \tipExtensionLength\, \tipDirectionVector\big)
      - \statePoint(\continuousTimePoint)}{\tipExtensionLength}
  = \tipDirectionVector ,
\end{equation*}
so $\featureMapTipDerivative(\historyWindowPath) = \identityOperator$. As
$\historyFeatureMap$ reads the instantaneous state alone, the retained past does not enter it,
and the horizontal term of Lemma~\ref{lem:isolation} vanishes,
$\partial\historyFeatureMap(\historyWindowPath) = 0$.
The total derivative comes entirely from the advance of the instantaneous state. Substituting
$\featureMapTipDerivative = \identityOperator$ into the closed
form~\eqref{eq:conclusion} gives the displayed law, in which
$\gradientOperator\valueFunctionHead(\statePoint(\continuousTimePoint))$ is the value
gradient $\gradientOperator_{\statePoint}\valueFunctional$ at the current state. This is the
law of \citet{doyaReinforcementLearningContinuous2000}.
\end{proof}

\begin{proof}[Proof of Corollary~\ref{cor:raw}]
Fix an admissible continuation $\admissibleContinuation$ and let $\tipExtensionLength$ be smaller
than $\lvert \windowRelativeOffset_{1} \rvert$, so that only the most recent sample point falls in the
appended piece. Node $j = 0$ reads the window's endpoint, hence
$\admissibleContinuation(\tipExtensionLength)$, contributing exactly
$\admissibleContinuation(\tipExtensionLength) - \admissibleContinuation(0)$ --- the endpoint
displacement, with no remainder. Node $j \geq 1$ reads the past value
$\historyWindowPath(\windowRelativeOffset_{j} + \tipExtensionLength)$, which does not involve
$\admissibleContinuation$ at all and contributes $\tipExtensionLength\,
\dot{\historyWindowPath}(\windowRelativeOffset_{j}^{+}) + o(\tipExtensionLength)$, the right
derivative existing because $\historyWindowPath$ is piecewise continuously differentiable, as
Assumption~\ref{ass:instderiv} requires. Both
contributions are of the form required by~\eqref{eq:coinvariant}, with a remainder independent of
$\admissibleContinuation$, so the feature map is coinvariantly differentiable with
\begin{equation*}
  \begin{gathered}
  \partial\historyFeatureMap(\historyWindowPath)
  = \big(0,\ \dot{\historyWindowPath}(\windowRelativeOffset_{1}^{+}),\ \dots,\
      \dot{\historyWindowPath}(\windowRelativeOffset_{m}^{+})\big), \\
  \featureMapTipDerivative(\historyWindowPath)\, \tipDirectionVector
  = (\tipDirectionVector, 0, \dots, 0) .
  \end{gathered}
\end{equation*}
The horizontal part reads only already-realised velocities and is therefore
control-independent, as Lemma~\ref{lem:isolation} requires. Its transpose
$\featureMapTipDerivative(\historyWindowPath)^{\transpose}$ is the projection onto the
most recent sample point. The closed form~\eqref{eq:conclusion} therefore contracts the output-map gradient
onto that sample point, leaving
$\gradientOperator_{\windowRelativeOffset_{0}}\valueFunctionHead$ alone and dropping the
remaining sample points under~\eqref{eq:luv}.
\end{proof}

\begin{proof}[Proof of Corollary~\ref{cor:signature}]
Fix an admissible continuation $\admissibleContinuation$ and slide the window by
$\tipExtensionLength$. Three things change: the oldest $\tipExtensionLength$ units are dropped, the
appended piece $\admissibleContinuation$ is added, and the augmentation's basepoint coordinate is
recomputed from the new left endpoint $\historyWindowPath(-\timeDelayPoint + \tipExtensionLength)$.
The first and third depend only on the retained past, not on $\admissibleContinuation$; write
$\slidingWindowSignature_{\tipExtensionLength}$ for the signature of the augmented retained piece,
so that by the augmentation factorisation~\eqref{eq:augchen}
\begin{equation*}
  \historyFeatureMap\big(\historyWindowPath \slidingWindowUpdate
    \admissibleContinuation_{\tipExtensionLength}\big)
  = \slidingWindowSignature_{\tipExtensionLength} \tensorProduct
    \pathSignature\big(\widetilde{\admissibleContinuation_{\tipExtensionLength}}\big).
\end{equation*}
The appended augmented segment has $1$-variation $O(\tipExtensionLength)$ as $\tipExtensionLength
\to 0^{+}$, since $\admissibleContinuation$ is Lipschitz, so the factorial bound
$\lVert \pathSignature^{(k)} \rVert \leq L^{k}/k!$ on a path of $1$-variation $L$
\citep{frizMultidimensionalStochasticProcesses} leaves only the level-one term at first order,
\begin{equation*}
  \pathSignature\big(\widetilde{\admissibleContinuation_{\tipExtensionLength}}\big)
  = \tensorAlgebraUnit
  + \big(\admissibleContinuation(\tipExtensionLength)
      - \admissibleContinuation(0),\ \tipExtensionLength,\ \beta \tipExtensionLength\big)
  + O(\tipExtensionLength^{2}),
\end{equation*}
with $\beta$ the basepoint slope. The first component is exactly the endpoint displacement --- this
is why the coinvariant form of Definition~\ref{def:horiz-vert} fits the signature without any
differentiability hypothesis on the continuation. Since
$\slidingWindowSignature_{\tipExtensionLength} = \slidingWindowSignature +
O(\tipExtensionLength)$ and the endpoint displacement is itself $O(\tipExtensionLength)$, their
cross term is $O(\tipExtensionLength^{2})$, and collecting orders gives~\eqref{eq:coinvariant} with
\begin{equation*}
  \begin{gathered}
  \featureMapTipDerivative(\historyWindowPath)\, \tipDirectionVector
  = \slidingWindowSignature \tensorProduct (\tipDirectionVector, 0, 0), \\
  \partial\historyFeatureMap(\historyWindowPath)
  = \lim_{\tipExtensionLength \to 0^{+}}
    \frac{\slidingWindowSignature_{\tipExtensionLength} - \slidingWindowSignature}
         {\tipExtensionLength}
  + \slidingWindowSignature \tensorProduct (0, 1, \beta) ,
  \end{gathered}
\end{equation*}
which is~\eqref{eq:sigtipderiv}. The horizontal part exists because the right derivative at the left
endpoint, $\dot{\historyWindowPath}((-\timeDelayPoint)^{+})$, does, $\historyWindowPath$ being
piecewise continuously differentiable under Assumption~\ref{ass:instderiv}; it enters Lemma~\ref{lem:isolation} and
Theorem~\ref{th:verification} only through its independence of the control, which holds because
the dropped piece and the basepoint are determined by the retained past alone. The control enters $\pathVelocity(\continuousTimePoint)$ only through
$\controlInputMatrix(\historyWindowPath)\, \controlPoint$, in the state channel; substituting
$\featureMapTipDerivative(\historyWindowPath) = \slidingWindowSignature \tensorProduct (\cdot, 0,
0)$ into the closed form~\eqref{eq:conclusion} yields the displayed control.
\end{proof}

 \endgroup

\section{Evaluation and training}\label{sec:evaluation-training}
\paragraph{Evaluation protocol.}
A fixed initial history $\initialHistoryFunction$ is used per environment, independent of the seed,
so the seed axis varies only the training random-number generator. The controlled and
uncontrolled trajectories start from the same $\initialHistoryFunction$, so the no-control
cost $\noControlCost$ (control $\controlPoint \equiv 0$) is measured against the same initial
condition as the controlled cost $\objectiveFunction$.

The oracle cost $\oracleCost$ is the discounted delayed linear-quadratic-regulator optimum,
exact for the two linear environments. For Mackey--Glass it is the delayed regulator of the system
linearised about $\targetState$ ($\linearDelaySystemStateMatrix = -\mu = -0.1$,
$\linearDelaySystemDelayedStateMatrix = \continuousDynamicsOperator'(\targetState) = -0.4$).
This is a near-optimal linear reference and not the exact nonlinear optimum.

The reported quantity is the excess cost over the oracle,
\begin{equation}
  \label{eq:relopt}
  \oracleExcessCost
  = \log_{10}\!\left(\objectiveFunction / \oracleCost\right),
\end{equation}
equal to $0$ if and only if the oracle cost is attained, and increasing with sub-optimality:
$\oracleExcessCost = 1$ at ten times, $2$ at a hundred times the oracle cost; lower is better. A related ratio-based comparison is used
by \citet{hosseinkhanBoucherEvidenceRegularisation2025}.
A seed is
called reliable when the controller improves on no control, that is, when $\objectiveFunction <
\noControlCost$; the excess cost of an unreliable run (diverging, or holding the wrong fixed point) is
uninformative and drawn off-scale. The reliability of a
representation is reported as the number of reliable test seeds.

\paragraph{Selection and training.}
The learning-rate grid is identical across representations within a learner, and is selected per
environment, as is the amplitude $\explorationAmplitude$ of the Ornstein--Uhlenbeck exploration
noise~\citep{doyaReinforcementLearningContinuous2000}. The grids, the selection rule and the retained
rates are listed in Appendix~\supplementRef{sec:hyperparameters}{C}. Training runs to an adaptive budget: a cap of $2000$ episodes with patience early-stopping
(patience $10$, at evaluation every $50$ episodes) and best-checkpoint restore. A run is
aborted and marked divergent once $\euclideanNorm{\statePoint}$ exceeds $10^{4}$. The
learning-rate and $\explorationAmplitude$ selection uses the held-out seeds
$\{40, 41, 42\}$; the reported study uses the disjoint test seeds $\{0, \dots, 9\}$. Seeding
is shared across representations, so a
between-representation difference reflects the representation and not the random-number
generator. All arithmetic is float64 end to end.

Three continuous-time learners are used, one for each algorithm of Section~\ref{sec:algorithms}, with
the Adam optimiser. The value-gradient learner, the continuous-time value-gradient
method of \citet{doyaReinforcementLearningContinuous2000}, reads the greedy control from the
critic gradient and a known input operator $\controlInputMatrix$, on a single
Robbins--Monro (single-timescale) update. The averaged actor--critic learns a critic and a
separate bootstrapped policy. The policy-gradient learner descends the Monte-Carlo gradient
of the discounted cost.

\paragraph{Failure modes.}
A non-finite cost from an
optimiser or gradient blow-up aborts a run --- up to about half of the actor--critic signature runs
on Mackey--Glass ($4/10$) --- and a divergence past the guard $\euclideanNorm{\statePoint} = 10^{4}$
ends the rest. Failed seeds are drawn off-scale in Figure~\ref{fig:results}.

\end{document}